\documentclass{article}

\usepackage{arxiv}

\usepackage[utf8]{inputenc} % allow utf-8 input
\usepackage[T1]{fontenc}    % use 8-bit T1 fonts
\usepackage{xurl}           % URL line breaks anywhere (loads url)
\usepackage{booktabs}       % professional-quality tables
\usepackage{amsfonts}       % blackboard math symbols
\usepackage{nicefrac}       % compact symbols for 1/2, etc.
\usepackage{microtype}      % microtypography
\usepackage{graphicx}
\usepackage[round,authoryear]{natbib}
\usepackage{amssymb}
\usepackage{amsmath}
\usepackage[caption=false,font=footnotesize,labelfont=sf,textfont=sf]{subfig}
\usepackage{float}
\usepackage{multirow}
\usepackage{makecell}
\usepackage{arydshln}
\usepackage{adjustbox}
\usepackage{upgreek}
\usepackage{amstext}
\usepackage{mathtools}
\usepackage{tabularray}
\usepackage{lscape}
\usepackage{hyperref}       % hyperlinks
\renewcommand{\appendix}{\par
  \setcounter{section}{0}\setcounter{subsection}{0}%
  \renewcommand{\thesection}{Appendix~\Alph{section}}%
  \renewcommand{\theHsection}{appendix.\Alph{section}}%
  \renewcommand{\thefigure}{\Alph{section}.\arabic{figure}}%
  \renewcommand{\thetable}{\Alph{section}.\arabic{table}}}

\title{LLMs for Reliable and Robust Emotion Annotations in Financial Corpora\thanks{This research was supported by an internal grant from the University of Illinois Gies College of Business.}}

\date{}

\newif\ifuniqueAffiliation
\uniqueAffiliationtrue

\ifuniqueAffiliation % Standard variant of author block
\author{ \href{https://orcid.org/0009-0006-7317-0723}{\includegraphics[scale=0.06]{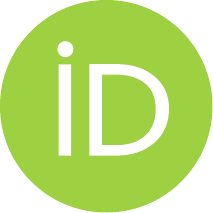}\hspace{1mm}Jamshed Kaikaus}\thanks{Corresponding author. The majority of this work was completed as a Ph.D. student at the University of Illinois Urbana-Champaign.} \\
	Informatics Program\\
	University of Illinois Urbana-Champaign\\
	614 E. Daniel Street, Champaign, IL 61820, USA \\
	\texttt{kaikaus2@illinois.edu} \\
	\And
	\href{https://orcid.org/0000-0002-7892-4460}{\includegraphics[scale=0.06]{orcid.pdf}\hspace{1mm}Robert J.~Brunner} \\
	Department of Accountancy\\
	University of Illinois Urbana-Champaign\\
	1206 South Sixth Street, Champaign, IL 61820, USA \\
	\texttt{bigdog@illinois.edu} \\
}
\else
\usepackage{authblk}

\newbox{\orcid}\sbox{\orcid}{\includegraphics[scale=0.06]{orcid.pdf}} 
\author[1]{%
	\href{https://orcid.org/0000-0000-0000-0000}{\usebox{\orcid}\hspace{1mm}David S.~Hippocampus\thanks{\texttt{hippo@cs.cranberry-lemon.edu}}}%
}
\author[1,2]{%
	\href{https://orcid.org/0000-0000-0000-0000}{\usebox{\orcid}\hspace{1mm}Elias D.~Striatum\thanks{\texttt{stariate@ee.mount-sheikh.edu}}}%
}
\affil[1]{Department of Computer Science, Cranberry-Lemon University, Pittsburgh, PA 15213}
\affil[2]{Department of Electrical Engineering, Mount-Sheikh University, Santa Narimana, Levand}
\fi

\renewcommand{\shorttitle}{LLMs for Reliable and Robust Emotion Annotations in Financial Corpora}

\hypersetup{
pdftitle={LLMs for Reliable and Robust Emotion Annotations in Financial Corpora},
pdfauthor={Jamshed Kaikaus, Robert J. Brunner},
pdfkeywords={large language model, emotion recognition, earnings calls, dataset annotation, multimodal, prompt engineering, audio-augmented prompting},
}

\begin{document}
\maketitle

\begin{abstract}
	Large language models (LLMs) have emerged as promising data annotators, yet their reliability and robustness for (i) subjective tasks such as emotion annotation, which often lack a gold standard because multiple reasonable interpretations exist for the underlying data, and (ii) high-stakes, domain-specific settings remain underexplored. Leveraging GPT-$4$o, this work develops and evaluates an explanation-driven framework for emotion annotation in financial earnings calls, using a two-stage prompt that first summarizes prepared remarks and then conditions on this summary to label each utterance while generating a natural-language explanation. Across ten system configurations, acoustic features are incorporated into prompts and the \texttt{temperature} parameter is varied to characterize the trade-off between model determinism and output diversity. Annotations are characterized by reliability, measured as internal consistency across repeated responses, together with explanation consistency and grounding, treating model-generated explanations as observable diagnostic signals. Findings indicate that low-temperature systems yield stable, grounded outputs and that, within fixed configurations, explanation consistency co-varies weakly but consistently with label agreement. In a crowdsourced preference study, graduate students with domain expertise showed a small, order-confounded preference for the low-temperature system and no reliable preference between prompts with and without acoustic features. Directional patterns are examined in two additional models, Llama $3.3$ and Claude Sonnet $4.6$, at a low temperature and the highest supported under the deployments used. These results characterize how prompt design and temperature shape the reliability and explanation consistency of LLM annotations in a subjective, domain-specific task, offering an evaluation protocol for settings without a gold standard.

\end{abstract}

% keywords can be removed

\section{Introduction}
\label{sec:introduction}

Obtaining robust annotations is a critical aspect of dataset curation and eventual model development in natural language processing (NLP). In real-world conversations, interactions are spontaneous and context-dependent, making annotation challenging due to the lack of ``ground truth" reference labels. Traditionally, this is addressed by aggregating human judgment to develop ``gold standard" labels, a practice increasingly understood to break down for genuinely subjective tasks, where multiple interpretations can be reasonable and no single ``correct" label may exist \citep{aroyo-welty_2015, plank-2022-problem, davani_dealing2022}. This is especially evident for emotion recognition \citep{chochlakis_emnlp2025}. It is further amplified in domain-specific contexts, such as financial settings (e.g., quarterly earnings conference calls, or earnings calls for short), where specialized terminology can obscure the underlying affective signal and strategic framing is often deliberately ambiguous, both widening the range of reasonable interpretation.

Despite these inherent issues with approximating a gold standard, many multimodal emotion recognition corpora have relied on crowdsourcing (e.g., CMU-MOSEI, CMU-MOSEAS) \citep{bagher-zadeh-etal-2018-multimodal, bagher-zadeh-etal-2020-cmu}. Yet, maintaining annotation quality at scale is both a resource-intensive and a time-consuming process \citep{llm_data_annotation_survey}. Furthermore, crowdsourced labels often depend on annotator subjectivity, which can potentially introduce biases and inconsistencies \citep{reliability_multi_annotator}. In fact, recent studies have raised concerns about the declining quality and reliability of crowdsourced annotations, citing issues such as inattentiveness and fatigue among workers, and the use of large language models~(LLMs) by annotators to expedite tasks \citep{10.1145/3578503.3583622, 10.1371/journal.pone.0279720, bad_crowd_workers}. These challenges are further exacerbated in domain-specific settings due to the limited pool of qualified annotators with the necessary specialized expertise \citep{kaikaus2}.

This has motivated research into alternative methods for generating reliable annotations, with LLMs recently emerging as consistent, efficient, and scalable annotators \citep{llm_data_annotation_survey}. By processing large volumes of data in a cost-effective manner, LLMs produce annotations whose quality and consistency are comparable to, and in some cases exceed, those obtained from crowd-workers \citep{gpt3_for_annotation1, gpt3_for_annotation2, doi:10.1073/pnas.2305016120, he2023annollm}. They have also been shown to exhibit strong emotional awareness and articulation capabilities, making them well-suited for emotion recognition tasks \citep{chatgpt_emotionally_aware}. Moreover, their extensive pretraining on diverse corpora suggests an aptitude for scenarios where domain-general and domain-specific language are interleaved, such as in earnings calls, where conversational discourse and finance-specific terminology co-occur \citep{kaikaus2}.

However, the use of LLMs requires careful validation. Prior work has observed fluctuations over the span of several months in the behavior and performance of early ChatGPT models \citep{Chen2023HowIC}. 
More broadly, LLMs can potentially propagate not only societal biases embedded in the training data but also user-specific biases introduced through faulty prompts \citep{pros_cons_using_llms,llm_data_annotation_survey}. Finally, these models are susceptible to generating both intrinsic hallucinations (i.e., incorrect or misleading responses that directly contradict the training data) and extrinsic hallucinations (i.e., responses that are speculative and unverifiable when compared to the training data), which can compromise the reliability of annotated data \citep{pros_cons_using_llms,llm_data_annotation_survey, llm_survey2}.

Nevertheless, the finance domain provides a compelling target for LLM-facilitated annotation, particularly with respect to the emotion recognition task \citep{kaikaus2}. Executives often calibrate language in public forums (e.g., earnings calls) to mask negative information and manage the public perception of their companies \citep{NBERw27950, kaikaus1}. Compounding this challenge, prior work has demonstrated that even graduate-level domain experts exhibit substantial disagreement when annotating emotion in this setting, reflecting the inherent subjectivity of the task \citep{kaikaus2}.  Such inconsistent or unreliable readings of key terms or rhetorical cues can propagate to downstream models (e.g., fraud detection, market movement prediction) and lead to costly decisions, underscoring the importance of reliably detecting emotions in financial communications.

To this end, we employ GPT-$4$o as an automatic annotator for emotions in financial corpora. Specifically, we annotate each utterance in the \textit{Question \& Answer}~(Q\&A) section of earnings calls for both emotion and emotion intensity. We propose a two-stage prompting strategy where the model first synthesizes relevant information from the \textit{Presentation} section of the call prior to assigning an emotion label to each utterance in addition to providing a justification for that label. Furthermore, we experiment with two annotation modes, one that considers only the transcript of the earnings calls and another that incorporates audio-derived features (such as prosody or acoustic indicators) alongside the text. Lastly, we modulate the LLM's \texttt{temperature} parameter during prompting to investigate the effect of determinism on the consistency and reliability of the annotations.

Given the absence of a gold standard for this task, we evaluate the LLM-generated annotations through a comprehensive, multi-faceted strategy that characterizes complementary internal properties rather than benchmarking against a fixed reference. First, we measure inter-rater agreement and reliability~(IRR) across different annotation sets prior to conducting a similar consistency and stability analysis of the corresponding explanations. We subsequently correlate the resulting annotation reliability and explanation similarity scores, examining whether
explanation consistency co-varies with label reliability.
Finally, we provide pairwise comparisons of the most promising annotation systems via a crowdsourced preference study. 

While the individual components of this approach (i.e., LLM-based emotion annotation, acoustic feature integration in prompts, and crowdsourced preference evaluation) are increasingly represented in the literature, we offer a bounded empirical test of what explanation consistency and grounding reveal beyond label-level reliability in a high-stakes, domain-specific setting. We therefore frame this work as an evaluation protocol for prompt-based annotators rather than a new annotator to be benchmarked against existing methods. 
As such, our main contributions are summarized as follows: 

\begin{itemize} 

\item We propose an explanation-driven framework for evaluating LLM-generated annotations in the absence of ground truth, treating model-generated rationales as observable, output-level artifacts and showing that explanation consistency is a useful internal diagnostic that co-varies, weakly but consistently, with annotation reliability within fixed configurations (i.e., with the prompt and \texttt{temperature} held fixed).
\item We introduce a grounding analysis that evaluates generated explanations against utterance-, task-, and annotation-derived targets across lexical, structural, and semantic dimensions, assessing the degree to which explanations reflect the inputs and outputs of the annotation process.
\item We conduct a systematic analysis of temperature-driven stochasticity and acoustic feature inclusion across ten prompt-temperature configurations, characterizing the trade-off between output diversity and stability.
\item We examine whether directional patterns hold in two additional models, Llama $3.3$ and Claude Sonnet $4.6$, across four prompt-temperature configurations.
\item We apply this framework to financial earnings call discourse, where executive strategic framing creates domain-specific annotation challenges.
\end{itemize}

The remainder of this paper is organized as follows. Section~\ref{sec:related_work} reviews prior research in prompt engineering, the application of LLMs as data annotators, and LLM explanation consistency and faithfulness. In Section~\ref{sec:task_and_data}, we define our task and provide details regarding our earnings call corpus. Section~\ref{sec:method} describes our LLM-based annotation methodology. In Section~\ref{sec:exp_results}, we provide details of our experimental setup and present the corresponding results. Finally, in Sections~\ref{sec:discussion}, \ref{sec:limitations}, and \ref{sec:conclusion}, we discuss our results, comment on the limitations of this study and future research directions, and offer some concluding remarks.

\section{Related Work}
\label{sec:related_work}

LLMs have gained significant traction for a wide variety of tasks, primarily due to the vast and diverse datasets utilized during their training. Harnessing the knowledge embedded within these models is a straightforward process facilitated through prompts, i.e., textual inputs provided to LLMs to elicit some output response.
Generally, prompts comprise four fundamental components: task instructions, contextual information, data, and style \citep{llm_survey1, llm_survey2}.  In this section, we discuss how two pivotal methodologies come into play, namely, in-context learning~(ICL) and prompt engineering, followed by a review of current research on LLMs as data annotators, and a discussion of recent work on LLM explanation consistency and faithfulness.

\subsection{In-Context Learning and Prompt Engineering}

First introduced alongside GPT-$3$ \citep{10.5555/3495724.3495883}, ICL is a paradigm that enables LLMs to perform tasks based on the context provided within the input prompt. Rather than relying on explicit retraining, the model leverages embedded instructions and examples to generate appropriate responses \citep{icl_survey, pros_cons_using_llms}. ICL manifests in two primary forms: zero-shot learning, where the model relies solely on its pre-existing knowledge to complete a task, and few-shot learning, where it is provided with several examples within the prompt to illustrate the desired behavior \citep{zero_shot_survey, llm_survey1, 10.5555/3495724.3495883, latif2023large, he2023annollm}. Although it may seem counterintuitive, well-crafted zero-shot prompts can, in certain cases, surpass the performance of their few-shot counterparts \citep{zero_shot_survey}. In fact, increasing the number of examples in a few-shot prompt does not always lead to improved performance and can sometimes yield diminishing or negative effects \citep{icl_survey}. Regardless, both forms of ICL prove valuable for tasks where explicit training data is scarce or unavailable, allowing the model to generalize from the provided context. 

Prompt engineering involves the strategic construction of inputs designed to elicit desired behaviors from LLMs, typically by optimizing the four aforementioned components to leverage the model's underlying mechanisms, domain knowledge, and, in many cases, ICL capabilities \citep{llm_survey1, llm_survey2}. One commonly employed technique is Expert prompting, where the model is instructed to assume a specific role or persona (e.g., ``You are an expert in this domain") to enhance response quality and specificity \citep{llm_survey1, llm_survey2}.  
More advanced prompting strategies have also been explored. Chain-of-Explanation~(CoE) prompting asks the model to explain and justify its answers, making it particularly useful for language understanding and reasoning tasks \citep{chain_of_explanation_prompting}.
A related approach, Chain-of-Thought~(CoT) prompting, encourages the generation of intermediate reasoning steps before arriving at a final answer \citep{chain_of_thought_prompts}, with Tree-of-Thought variants further instructing the model to consider multiple solution paths before selecting the most plausible one \citep{tree_of_thought_prompts}. 
However, CoT reasoning priors have been shown to dominate final predictions in subjective tasks, with the model's generated reasoning chains remaining largely unchanged regardless of the demonstrations provided in the prompt \citep{chochlakis_icassp2025}. 
Another approach is the Self-Consistency technique, which leverages the model’s inherent nondeterminism to refine outputs by prompting multiple responses and subsequently selecting the most consistent answer \citep{wang2023selfconsistency}.

Collectively, ICL and prompt engineering techniques play a critical role in optimizing LLM performance, allowing models to undertake complex tasks without extensive retraining or fine-tuning. These methodologies enhance the adaptability and effectiveness of LLMs across a variety of domains.

\subsection{LLMs as an Alternative Approach to Data Annotation}

LLMs have been utilized for data annotation for a wide variety of tasks \citep{llm_data_annotation_survey}. Several studies have explored using GPT-$3$ to annotate both sequence- and token-level NLP tasks, including topic classification, sentiment analysis, and named entity recognition \citep{gpt3_for_annotation1, gpt3_for_annotation2}. \citet{doi:10.1073/pnas.2305016120} compared annotations obtained from domain experts, crowd-workers, and ChatGPT for several multi-class classification tasks, finding that ChatGPT outperformed human annotators on most tasks. Similarly, \citet{he2023annollm} developed AnnoLLM, a GPT-$3.5$-based annotation system designed to mimic the guidance typically provided to human annotators through an ``explain-then-annotate" approach. In the financial domain, \citet{aguda2024_financial-annotation-llms} examined LLMs as annotators for relation extraction, finding that LLM-generated labels can substitute for non-expert crowd-workers on a substantial portion of the dataset, while defining a confidence-based metric to flag the remaining instances requiring expert intervention. More recently, \citet{lin_neurips2025} proposed ACT, a pipeline in which one model annotates and a second serves as a critic to flag suspicious labels for targeted human review, achieving substantial reductions in human annotation cost while maintaining downstream performance for a variety of NLP and computer vision tasks.

\paragraph{LLM-Based Emotion Annotation} With respect to the task of emotion recognition, research suggests that ChatGPT exhibits a high level of emotional awareness, demonstrating strong capabilities in identifying and articulating emotions compared to humans \citep{chatgpt_emotionally_aware}. In fact, GPT-$3.5$ and GPT-$4$ have been shown to produce more reliable and stable annotations for emotion and related attributes in financial corpora, when compared to crowd-workers \citep{kaikaus2}. 
\citet{llm_emotion_capabilities} evaluated the ability of GPT-$4$ to annotate for emotion in text data, finding that human evaluators preferred LLM-generated labels over human annotations and that models trained on those labels outperformed those trained on human-labeled data. In a follow-up study, \citet{niu_tac2025} found broader alignment between GPT-$4$ and human-annotated labels and a consistent preference for the more nuanced emotion descriptions produced by the model, while cautioning that systematic differences between LLM and human labels may narrow the diversity of emotional interpretations and that subtle, context-sensitive judgments risk being lost.
Separately, \citet{chochlakis_emnlp2025} proposed a framework leveraging LLMs to identify and correct unreasonable annotations in subjective tasks such as emotion recognition, finding that LLMs can assess label reasonableness while preserving legitimate variation in human perspectives.

LLMs have also been shown to aid in the annotation of emotions leveraging other modalities. \citet{latif2023large} developed an approach that incorporated audio context (e.g., pitch and gender) into ChatGPT to annotate speech emotion recognition~(SER) data. Various works have extended this idea by incorporating textual acoustic-feature descriptors into prompts to re-annotate or predict emotion in existing datasets, such as IEMOCAP and MELD \citep{santoso_icassp2024, wu_beyond2025}.
\citet{jing2024_melt} prompted GPT-$4$o to reason about probable acoustic characteristics of an utterance from text alone as an intermediate step before emotion labeling, finding that this CoT approach yielded annotations more preferred by human evaluators and improved downstream SER performance.

Taken together, these works demonstrate that LLMs are capable and scalable emotion annotators, with evidence of strong alignment with human judgment and downstream utility across multiple modalities. However, the reliability of LLM-generated labels and the conditions under which they can be trusted remain open questions, particularly in high-stakes, domain-specific settings where strategic language and specialized terminology add further complexity to an already subjective task.

\subsection{LLM Explanation Consistency and Faithfulness}
The reliability of LLM-generated rationales as interpretive artifacts has attracted growing attention. \citet{zhao2025pex} introduced PEX, a measure of the degree to which a free-text explanation logically supports its associated prediction, finding that the majority of LLM-generated explanations lack this property. A related line of work frames the problem as one of iterative self-improvement, proposing the SR-NLE framework where models critique and refine their own post-hoc natural language explanations through successive iterations without external supervision \citep{wang-atanasova_emnlp2025}. 

The consistency of outputs across repeated sampling has also been studied as a signal in its own right. SelfCheckGPT treats inconsistency among repeated responses to the same prompt as a reference-free indicator of hallucinations \citep{selfcheckgpt}. Semantic entropy measures uncertainty over clusters of sampled generations that share the same meaning and has been used to detect hallucinations in question-answering tasks \citep{kuhn2023semantic, farquhar2024semantic}. While these works treat inconsistency among sampled outputs as an indicator of uncertainty or of hallucination, in a subjective task it may instead reflect legitimate interpretive variation \citep{chochlakis_emnlp2025, lu2026aligning}. Moreover, whether the explanations accompanying generated outputs remain stable, and whether that stability adds information beyond agreement on the predictions they explain, remain open questions.

\section{Task Definition and Dataset}
\label{sec:task_and_data}
In this work, we aim to obtain annotations for Financial Multimodal Emotion Recognition in Conversation~(FMERC), a multimodal, multi-label variation of general ERC, tailored for financial discourse. Our goal is to predict the presence of each emotion for each statement, or utterance, made by an executive or financial analyst during the Q\&A portion of an earnings call, operating under the assumption that multiple emotions can exist simultaneously for each individual utterance.

\subsection{Financial Multimodal Emotion Recognition in Conversation}
We formally define the FMERC task as follows. Let $U$ be a sequence of $T$ utterances obtained from the Q\&A section of an earnings call, i.e., $U = [u_1,\dots,u_T]$ where each utterance $u_t$ is composed of $N$ modalities,  $u_t = (u_t^{m_1},\ldots,u_t^{m_N})$. 
We consider a fixed set of $K$ emotions $\mathcal{E}$, where each emotion is assigned an intensity from the ordered set $\mathcal{I}=\{0,\dots,L-1\}$. Thus, each utterance $u_t$ has an associated emotion label set $Y_t$, defined over $\mathcal{E}$, formally expressed as:
\begin{equation*}
    Y_t = \big\{(e, y_t(e)) \mid e \in \mathcal{E}, y_t(e)\in \mathcal{I}\big\}\text{.}
\end{equation*}
Let $s_t = s_{\phi(u_t)} \in S$ denote the speaker of utterance $u_t$, where $\phi(\cdot)$ is a function mapping each utterance to its corresponding speaker and $S$ is the set of $M\geq2$ speakers in the conversation. The full conversation $C$ can then be represented as $C = \big[(u_1, s_1, Y_1), \dots, (u_T, s_T, Y_T) \big]$.
At time $t$, the model conditions only on the left context $C_t$ without labels, denoted as:
\begin{equation*}
C_t = \big[(u_1, s_1), \dots, (u_{t-1}, s_{t-1})\big],
\end{equation*}
that is, the sequence of all utterances preceding $u_t$ and their associated speakers.

The FMERC task therefore aims to learn a function $f(\cdot)$, parameterized by $\theta$, that predicts the presence of each emotion in $\hat{Y}_t$, conditioned on the current utterance, its speaker, and prior context: 
\begin{equation*}
    \hat{Y}_t = f(u_t, s_t, C_t; \theta).
\end{equation*}

The benefit of formulating our task in this manner, where models have to explicitly predict the presence and intensity of each emotion, is that it ensures a more complete coverage of the label space by allowing them to learn both positive and negative examples. That is, models can disambiguate co-occurring emotions in addition to those that are mutually exclusive, which prevents them from ignoring rare or hard-to-detect emotions.

\subsubsection{Labels} In practice, we annotate for \text{$K = 8$} emotion labels, comprising four diametrically opposing pairs drawn from Plutchik's Wheel of Emotion \citep{Plutchik1980}: $\big\{$Anger\slash Annoyance, Anticipation\slash Interest, Disgust, Fear\slash Apprehension, Happy\slash Joy, Sad, Surprise, and Trust\slash Acceptance$\big\}$. Moreover, taking inspiration from \citet{ordinal_emotion}, we simulate the ordinal nature of emotion using $L=4$ intensity ratings via a $[0,3]$ Likert scale. If all emotions are rated as $0$, i.e., the intensities are annotated as \textit{Not Present}, this implicitly classifies the utterance as the \textit{Neutral} emotion. By adopting this annotation scheme, we enable a structured representation of emotion while incorporating both categorical and intensity-based information, ensuring flexibility for downstream modeling tasks.

\subsection{Earnings Call Corpus}

While firms must file Forms $10$-Q and $10$-K each quarter, hosting an earnings call is voluntary and widely used to contextualize filings and communicate strategy to investors and analysts. These conversational forums are typically organized into a \textit{Presentation} section with prepared remarks by executives and a Q\&A segment with unscripted dialogue led by analysts \citep{kaikaus2}. Unless noted otherwise, our task is specifically framed with respect to the Q\&A, whose conversational yet technical style blends domain-general and finance-specific language, exhibiting richer, more variable emotional content. 

In this study, we annotate a random sample of $118$ earnings calls, obtained under license from S\&P Global, Inc., via the Gies College of Business at the University of Illinois. The professionally prepared transcripts and separately hosted audio recordings were manually sourced from Capital IQ Pro, a proprietary market intelligence platform. As such, there are various obstacles for which we must account, including occasional transcript–audio mismatches (e.g., tokenization or word-choice differences) and variable recording quality (e.g., compression artifacts, teleconference noise).

\subsubsection{Preprocessing and Segmentation}
\label{sec:task_and_data:preprocessing}
In conversation-based tasks such as FMERC, properly aligning and segmenting the data from each modality is a crucial preprocessing step. We employ forced alignment to map each transcript token to the corresponding spoken word in the recording. Specifically, we utilize the Gentle aligner \citep{gentle}, a double-pass forced aligner built on Kaldi \citep{kaldi_toolkit} that synchronizes text and speech by determining word boundaries in audio recordings. Prior to alignment, transcripts are normalized, stripped of punctuation, and mapped to phonemes via the CMU Pronouncing Dictionary \citep{cmudict}, with out-of-vocabulary items approximated by a grapheme-to-phoneme model. Gentle then applies Kaldi’s pre-trained time-delay neural network acoustic model \citep{kaldi_aspire_submission_paper} 
to align phoneme sequences to audio \citep{genlte_explanation_how_works}, yielding word-level timestamps while tolerating minor transcript mismatches.

\begin{table}[!t]
\caption{Mean and standard deviation ($\mu\pm\sigma$) of 
various attributes of the $118$ earnings calls in the dataset.}
\label{tab:data_stats:llm_eval}
\centering
\renewcommand{\arraystretch}{1.2}
\newcolumntype{L}[1]{>{\raggedright\arraybackslash}p{#1}}
\newcolumntype{C}[1]{>{\centering\arraybackslash}p{#1}}
\newcommand{\colonewidth}{97.5pt}%{.25\textwidth}
\newcommand{\colotherwidth}{136.5pt}%{.35\textwidth}
\newcommand{\coltwowidth}{97.5pt}%{.25\textwidth}
\begin{tabular}{L{\colonewidth} C{\colotherwidth} C{\coltwowidth}}
\toprule
\centering{\multirow{2}{*}{\shortstack{\textbf{Subset}\\\textbf{Attribute}}}} 
  & \multirow{2}{*}{\shortstack{\textbf{per}\\\textbf{Earnings Call (Q\&A)}}} 
  & \multirow{2}{*}{\shortstack{\textbf{per}\\\textbf{Utterance}}} \\
  & & \\
\midrule
\# of Speakers   & $11.74 \pm 2.96$       & --                   \\
\# of Utterances & $34.69 \pm 11.47$      & --                   \\
\# of Sentences  & $202.52 \pm 38.57$     & $5.84 \pm 4.98$     \\
\# of Tokens     & $4239.92 \pm 721.24$   & $122.24 \pm 112.50$ \\
Duration (sec.)  & $1451.71 \pm 252.57$   & $41.85 \pm 38.96$   \\
\bottomrule
\end{tabular}
\end{table}

To mitigate recording artifacts common to teleconference audio, we run alignment twice per call, once on the original audio and once on a noise-reduced version produced with the open-source \texttt{noisereduce} library \citep{tim_sainburg_2019_3243139}. We then validate each extracted segment with an auxiliary transcription pass using Whisper \citep{whisper}, comparing the resulting text’s similarity and word usage to the corresponding transcript segment. All utterances in the $118$ calls passed this check, so none were removed.

This process facilitates the extraction of utterances while preserving both linguistic and acoustic integrity, which is essential for downstream analysis. Subsequent to completion, our corpus contains $4{,}093$ utterances spoken by $662$ unique speakers across $40$ companies. Additional dataset attributes are summarized in Table~\ref{tab:data_stats:llm_eval}.

\section{LLM-Based Annotation Methodology}
\label{sec:method}

In this work, we employ GPT-$4$o (\texttt{gpt-4o}) as our  LLM-based annotator, investigating how recent developments in prompt engineering and model configuration affect the consistency of LLM-generated annotations, using the consistency and grounding of their accompanying explanations as internal diagnostics.  Specifically, we refine prompt design and incorporate text descriptors of acoustic features while varying deterministic parameters to better understand their influence on annotation behavior.

\subsection{Prompt Engineering and Design}

\begin{figure}[!t]
\centering
  % .5\textwidth for two column
  \includegraphics[width=.83\linewidth]{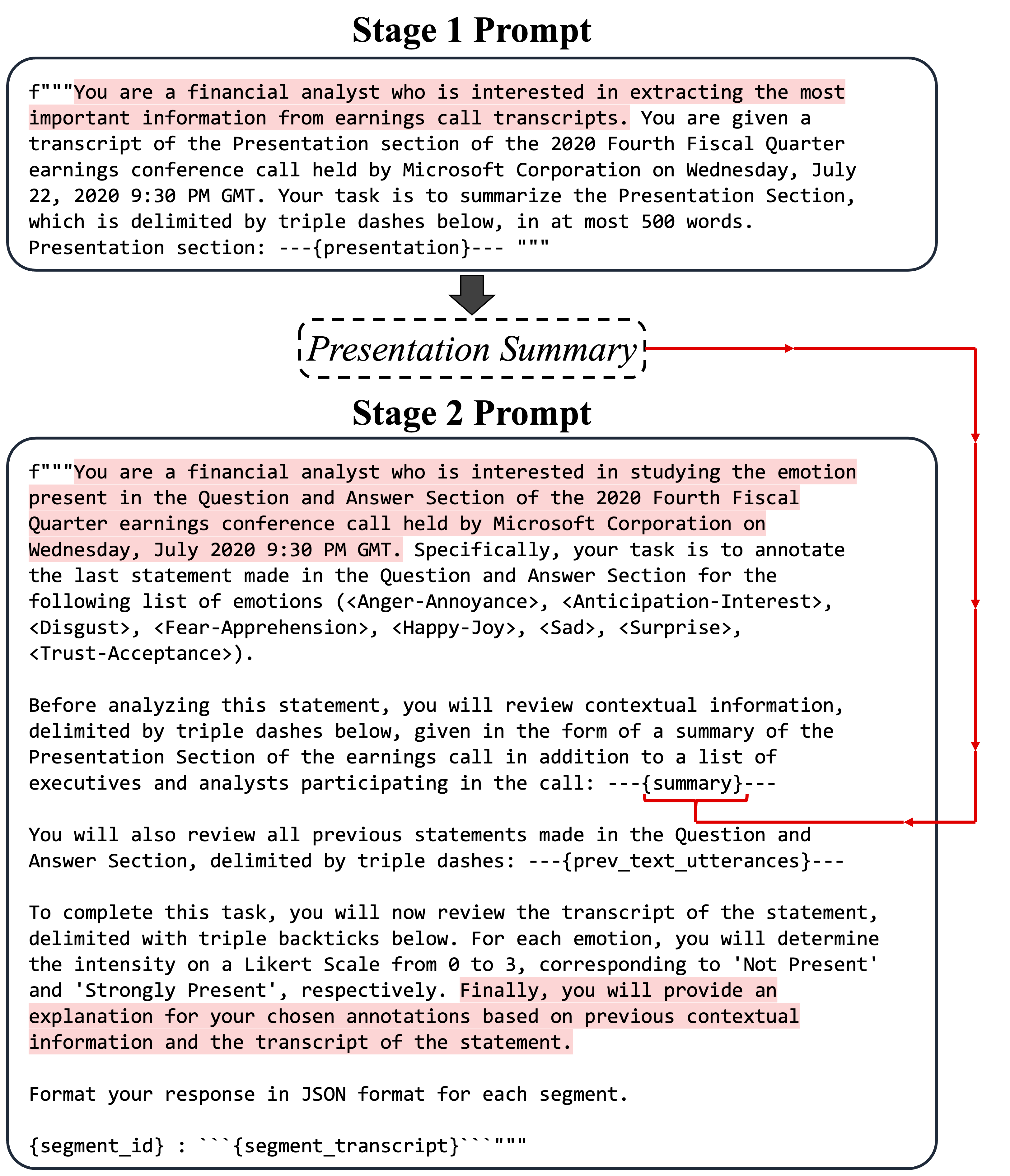}
  \caption{\textbf{Example of the Two-Stage Prompt.} This cumulative prompt incorporates techniques based on Expert and Chain-of-Explanation prompting in addition to instructions to augment annotation outputs with explanations.} 
  \label{fig:twostage_new}
\end{figure}

We employ a two-stage prompt due to its demonstrated ability to synthesize contextual information effectively and provide reliable emotion annotations \citep{kaikaus2}. In the canonical formulation \citep{kaikaus2}, Stage 1 instructs the model to summarize the \textit{Presentation} section of the earnings call in at most 500 words.
Stage 2 then sequentially annotates each utterance from the Q\&A, conditioning on the previously generated summary and participant metadata. Both stages are executed in a zero-shot setting, with no examples provided in the prompt.
The Stage 1 summary is regenerated with each invocation of the prompt, such that variation observed across repeated invocations reflects both the summarization and annotation stages rather than Stage 2 alone.
Beyond supporting more structured and transparent reasoning, this format accommodates layered prompts that can be modified to incorporate expert role assignment, sequential dialogue modeling, and acoustic context. As such, it offers a robust and flexible foundation for advanced prompt engineering strategies while maintaining a structured separation of task instructions, contextual information, and output format components. 

Building upon this two-stage prompt template, we propose the text-only Two-Stage Prompt, which incorporates several modifications that target domain specificity, transparency, and robustness to conversational context.
The first major enhancement adopts principles from Expert prompting~\citep{llm_survey1, llm_survey2}, a strategy shown to improve response quality and task specificity. Here, LLMs are instructed to assume the role of a financial analyst both when summarizing the \textit{Presentation} section and when annotating individual utterances.
Drawing inspiration from CoE prompting strategies \citep{chain_of_explanation_prompting, he2023annollm}, the task instructions are revised such that the model is now required to justify each assigned emotion label with a brief explanation, with the aim of improving transparency and enabling post-hoc inspection of model outputs. 
The resulting explanations are treated as observable artifacts whose consistency across repeated responses and grounding in the input serve as output-level diagnostics of stability and relevance, respectively, without presupposing that they faithfully reflect the model's internal annotation process.

A second structural modification implements a cumulative (i.e., sequential) prompting framework in the second stage to better simulate real-time processing of earnings calls. Specifically, a new prompt is constructed for each utterance, incorporating all preceding utterances, relevant metadata, and the previously generated \textit{Presentation} summary to maintain conversational continuity and compensate for the lack of persistent memory in the Chat Completions API. A full illustration of the updated prompt components is provided in Figure~\ref{fig:twostage_new}.

\begin{figure}[!t]
\centering
  % .5\textweidth for two column
  \includegraphics[width=.83\linewidth]{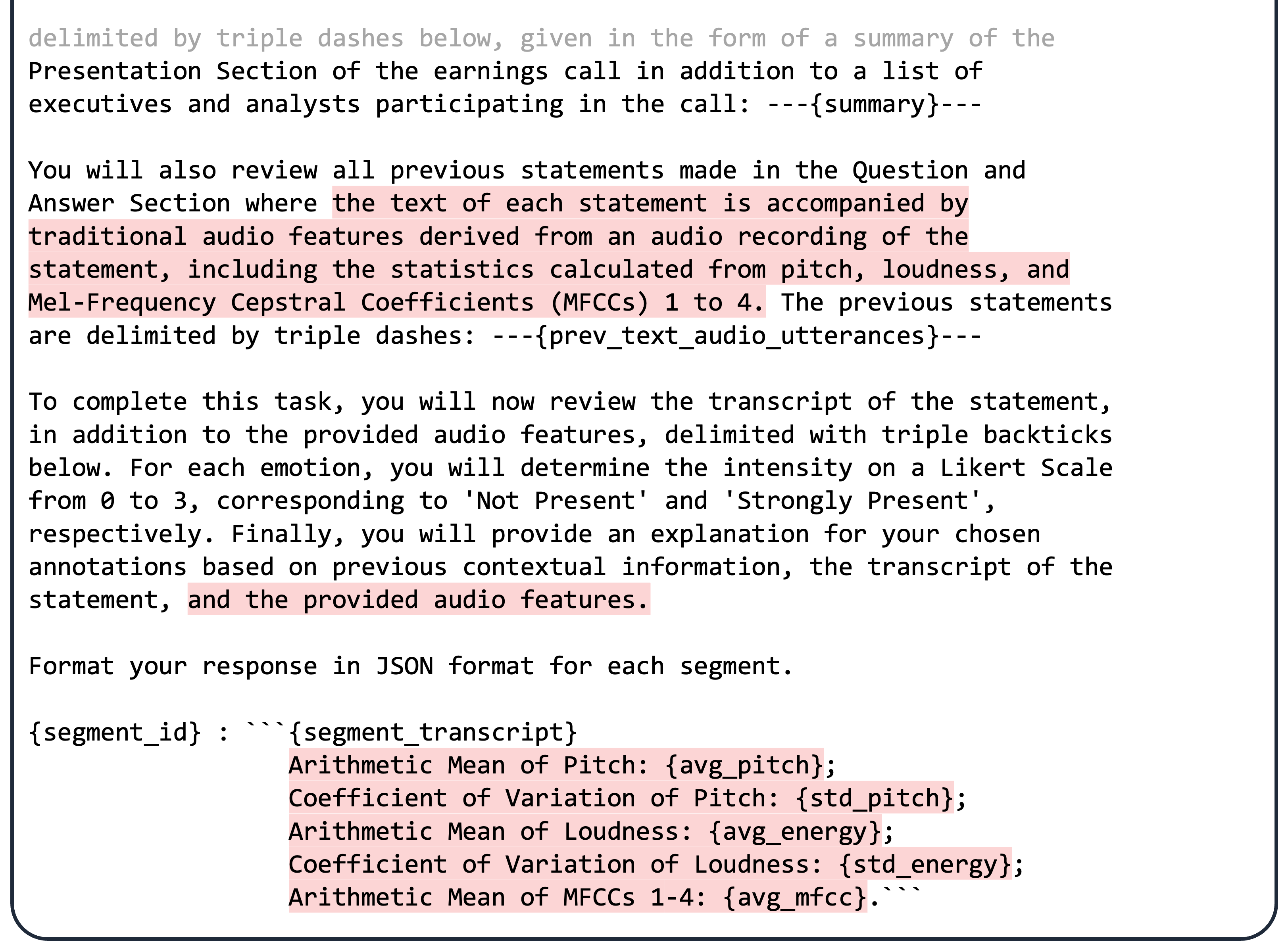}
  \caption{\textbf{Example of the Two-Stage Audio Prompt.} Statistics regarding pitch, loudness, and MFCCs 1--4 are incorporated into the second stage as additional contextual information.} 
  \label{fig:twostage_new_audio}
\end{figure}

Lastly, we explore the effect of integrating acoustic features into the prompt as text, with the aim of conveying paralinguistic cues that the transcript alone omits. Inspired by the approach proposed by \citet{latif2023large}, we introduce the Two-Stage Audio Prompt, an audio-augmented variant that incorporates acoustic features extracted from both the current and preceding utterances into the prompt. We include prosodic and cepstral descriptors, i.e., pitch, loudness, and Mel-Frequency Cepstral Coefficients~(MFCCs) 1--4, computed via openSMILE's extended Geneva Minimalistic Acoustic Parameter Set~(eGeMAPS) \citep{opensmile, gemaps}. For each feature, we compute the mean over each utterance, along with the coefficient of variation for pitch and loudness, using the noise-reduced audio described in Section~\ref{sec:task_and_data:preprocessing}. These statistics are  embedded alongside the transcribed utterance to provide additional context regarding the speaker's non-verbal communication and, potentially, affect. By combining linguistic, contextual, and acoustic signals, this prompt design gives the model access to some of the vocal information available to human listeners, albeit only as utterance-level summaries. Figure~\ref{fig:twostage_new_audio} depicts how audio features are incorporated into the prompt structure.

\subsection{Controlling Deterministic Behavior in LLMs}

To elicit potentially divergent, but still plausible, interpretations of the input, we modulate output determinism via the \texttt{temperature} parameter. When generating output text, GPT-$4$o ranks a candidate set of next tokens by predicted probability. Temperature rescales these probabilities and thus controls output variability, where values near zero concentrate probability mass on the most likely tokens, while higher values introduce greater diversity. 
Nucleus sampling, the other principal mechanism for altering model stochasticity, restricts the candidate set to the smallest number of tokens whose cumulative probability exceeds a specified threshold. To avoid confounding effects, we fix \texttt{top\_p} at $1.0$, thus leaving the candidate set untruncated.

As such, we vary only the \texttt{temperature} parameter over $\big[0,\allowbreak\ 10^{-6},\allowbreak\ 0.1,\allowbreak\ 0.5,\allowbreak\ 1.0\big]$.  This single-parameter schedule provides fine-grained control over the model's output determinism and enables analysis of how different levels of determinism affect the reliability of LLM-generated emotion labels and the consistency and grounding of their explanations in financial speech.

\section{Experimental Setup and Results}
\label{sec:exp_results}

In this section, we detail the multi-faceted strategy used to evaluate GPT-$4$o as an annotator of financial corpora for both emotion and emotion intensity. For each annotation system, also referred to as a configuration (i.e., a unique prompt and \texttt{temperature} pairing), we augment conventional reliability metrics with an evaluation of explanation consistency and stability across multiple linguistic dimensions. We subsequently examine whether explanation consistency co-varies with annotation reliability before assessing the grounding and alignment of the explanations with the task objectives and the label space. The most promising systems are then compared by graduate students with domain expertise in a preference study, which measures relative preference between their outputs. Finally, a focused analysis of two additional models, Llama $3.3$ and Claude Sonnet $4.6$, assesses whether the resulting directional patterns transfer.

To isolate the effect of each design choice, the analyses that follow compare each annotation system against a corresponding baseline condition. The Two-Stage Prompt serves as the baseline for the Two-Stage Audio Prompt, isolating the contribution of the acoustic features, while comparisons across the \texttt{temperature} schedule capture the effect of output stochasticity. For the grounding analysis, utterances sampled from unrelated earnings calls further serve as a baseline for how similar explanations appear to generic financial discourse.

For each annotation system, we solicit three distinct responses per utterance. To contextualize the computational cost of this pipeline, the GPT-$4$o runtime per $100$ utterances averaged approximately $4$ minutes for the Two-Stage Prompt and $4.5$ minutes for the audio-augmented variant across all temperature settings. These outputs are then utilized to examine GPT-$4$o at the system level, considering two scopes: \textit{intra-system} (i.e., local), which focuses on the consistency and stability of outputs within an annotation system, and \textit{inter-system} (i.e., global), which examines pairwise cross-system variability. In the subsections that follow, we describe each of these components in turn and directly present the associated quantitative and qualitative results.

\subsection{Annotation Agreement and Reliability}
\label{sec:exp_results:agreement_reliability}

The first component of our investigation applies IRR metrics to assess the consistency of LLM-generated emotion annotations. Building upon the system-level scopes defined above, we now introduce an annotation-level perspective referred to as \textit{overall-intensity}. Here, intensity ratings for each emotion are treated as ordinal values and compared across utterances for both intra- and inter-system scopes. Consensus is quantified using an ordinal similarity function~\citep{ordinal_emotion} for pairwise annotation, or label, agreement and Krippendorff’s Alpha ($\alpha$)~\citep{Krippendorff2011ComputingKA} as the primary IRR statistic. Analyses of the annotations at two additional levels of granularity are provided in \ref{appendix:agreement}.

\begin{figure}[!t]
\centering
\subfloat[Ordinal Similarity]{%
    \includegraphics[width=.83\linewidth]{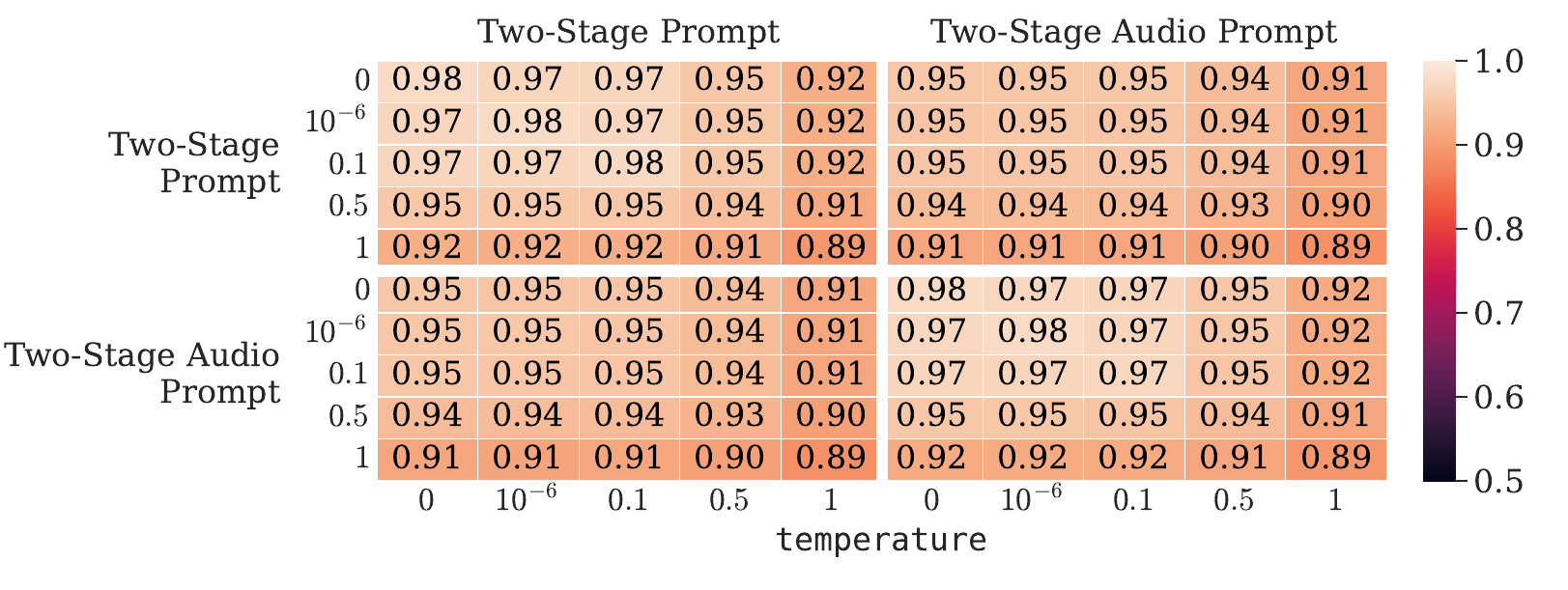}%
    \label{fig:similarity_heatmap}%
}\\[-0.5pt]
\subfloat[Krippendorff's Alpha ($\alpha$)]{%
    \includegraphics[width=.83\linewidth]{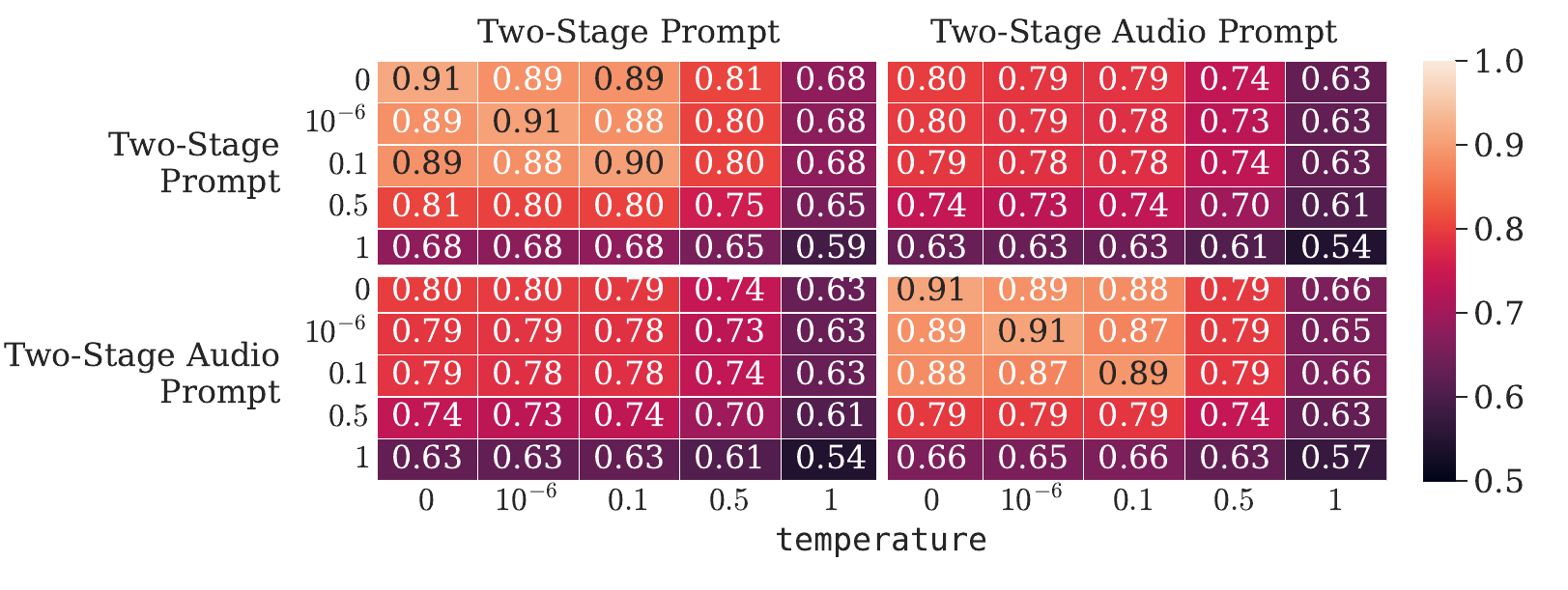}%
    \label{fig:irr_heatmap}%
}

\caption{\textbf{Heatmaps of GPT-4o overall-intensity annotation agreement and reliability.} Intra-system (diagonal) and inter-system (off-diagonal) comparisons of (a) ordinal similarity and (b) Krippendorff's Alpha~($\alpha$).} 
\label{fig:similarity_irr_combined_heatmap}
\end{figure}

\subsubsection{Overall-Intensity Agreement}

We adopt an ordinal similarity function   $\text{ORD}(A,B)$ that penalizes mismatches based on severity \citep{ordinal_emotion, Krippendorff2011ComputingKA}. Specifically, this formulation penalizes disagreements in proportion to the distance between their intensity levels, with larger discrepancies (e.g., \textit{Not Present} vs. \textit{Strongly Present}) incurring greater penalties than those that are less extreme (e.g., \textit{Not Present} vs. \textit{Present}). More formally, given two annotation sets $A$ and $B$, ordinal similarity is defined as:
\begin{equation*}
    \text{ORD}(A,B) = 1 - \frac{1}{|E^*|} \sum_{e \in E^*} \frac{| A_e - B_e |}{3}\text{,}
\end{equation*}
where $e$ refers to a specific emotion in $E^*$, the set of emotions assigned an intensity greater than \textit{Not Present} by at least one annotator, i.e., $e \in E^*\subseteq \mathcal{E}$. This framing allows $\text{ORD}(A,B)$ to account for disagreement proportional to emotion intensity while ensuring a bounded score in $[0,1]$.

The resulting similarity scores at the overall-intensity level are visualized in Figure~\ref{fig:similarity_heatmap}. The diagonal entries reflect the internal agreement of each of the ten annotation systems, while the off-diagonal values represent cross-system similarity. Notably, agreement remained high throughout all comparisons ($\geq 0.89$), a byproduct of the partial agreement reward that characterizes ordinal similarity. Furthermore, the inter-system pairs that achieved the highest similarity, $0.97$, utilized the same prompt variant across the three lowest \texttt{temperature} values. In contrast, systems employing the audio-augmented prompt saw a consistent drop in similarity compared to their text-only counterparts at the same deterministic settings, suggesting that access to acoustic information encourages more varied interpretations of an input utterance.

\subsubsection{Overall-Intensity Reliability}

While $\text{ORD}(A,B)$ provides a bounded measure of pairwise similarity between annotation sets, it does not by itself correct for agreement that may arise by chance. To obtain a more robust estimate of IRR, we leverage Krippendorff's Alpha ($\alpha$)~\citep{Krippendorff2011ComputingKA} as it can generalize to an arbitrary number of annotators, remain robust to missing data, and support multi-label annotations across diverse data types by allowing the user to specify an appropriate distance function. More formally, let $N$ represent the number of data instances and let $N_c$ and $N_k$ be the number of instances assigned labels $c, k \in M$, respectively. Given the observed coincidences $o_{ck}$ between $c$ and $k$ and a difference function $\delta(\cdot)^2$, $\alpha$ is computed as follows:
\begin{align*}
    \alpha
    &= 1 - \frac{\overbrace{\frac{1}{N}\sum_{c \in M}\sum_{\substack{k \in M \\ c \neq k}} o_{ck} \, \delta(c,k)^2}^{D_o}}
    {\underbrace{\frac{1}{N(N-1)}\sum_{c \in M} N_{c} \Big(\sum_{\substack{k \in M \\ c \neq k}} N_{k} \, \delta(c,k)^{2} \Big)}_{D_e}}\text{,}
\end{align*}
where $D_o$ are the observed disagreements and $D_e$ are the disagreements expected by chance.
The resulting output of this calculation lies in $[-1, +1]$, where $\alpha = 1$ indicates perfect reliability, $\alpha = 0$ suggests the annotations are not reliable, and $\alpha < 0$ points to systematic disagreement and high unreliability \citep{ Krippendorff2011ComputingKA}. To better align with the aforementioned agreement measure, we compute an ORD-based $\alpha$ using the \texttt{Fast-\allowbreak Krippendorff} library \citep{fast_krippenddorff_ordinal}, where, following common practice, we treat $\alpha > 0.80$ as evidence of high reliability. 

As shown in Figure~\ref{fig:irr_heatmap},
$\alpha$ yielded much lower scores in contrast to the uniformly high ordinal similarity, offering a complementary view of annotation consistency. Intra-system IRR values remained strong for systems with \texttt{temperature} values between $0$ and $0.1$. Conversely, the inter-system results diminished substantially, with $\alpha$ falling to between $0.54$ and $0.68$ in comparisons involving systems with a \texttt{temperature} of $1.0$.
The behavior exhibited by inter-system reliability supports the notion that increasingly ``creative" LLMs elicit less stable and more volatile annotations, despite the aforementioned similarity analysis illustrating that this variability manifests as minor differences in emotion intensity ratings.

\subsection{Explanation Consistency and Stability}
\label{sec:exp_results:explanation_consistency}

Traditional agreement and IRR metrics are defined over discrete labels and therefore cannot be directly applied to long-form natural language explanations. Given that our objective is to assess the consistency and stability of GPT-$4$o's explanations, our aim is instead to model their lexical (i.e., word usage), structural (i.e., word distribution and topical patterns), and semantic (i.e., underlying meaning) characteristics. To this end, we employ Term Frequency–Inverse Document Frequency~(TF-IDF) \citep{tf_idf_paper}, the Distributed Bag-of-Words~(DBOW) variant of Doc2Vec \citep{doc2vec}, and Sentence-BERT~(SBERT) \citep{sentbert} to capture these respective properties, and use the resulting vector representations to underpin our analysis of explanation stability and consistency.

To facilitate our comparisons, we employ cosine similarity. Formally, given two distinct LLM-generated explanations $x_i$ and $x_j$ with corresponding vector representations $v_{x_i}$ and $v_{x_j}$, cosine similarity is calculated as:
\begin{align*}
    \text{cosine\_sim}(v_{x_i}, v_{x_j}) = \frac{v_{x_i}\cdot v_{x_j}}{\|v_{x_i}\| \, \|v_{x_j}\|}\text{,}
\end{align*}
where the resulting score lies in $[-1,1]$.
As such, we compute pairwise cosine similarity between explanations for each annotation system at both the intra- and inter-system scopes. We perform this analysis independently for TF-IDF, Doc2Vec-DBOW, and SBERT embeddings, and summarize the resulting intra- and inter-system similarities as heatmaps.

Both the TF-IDF and Doc2Vec-DBOW models are fit separately for each LLM on the explanations produced across both prompt types and all \texttt{temperature} settings, while a second model of each type, additionally fit on the utterances, task instructions, and utterance-annotation composites, is used for the grounding analysis in Section~\ref{sec:exp_results:explanation_quality}. Prior to fitting, texts are lowercased, tokenized, and stripped of punctuation and stopwords. TF-IDF is computed over unigrams with smoothed inverse document frequency weighting and L2 normalization, while Doc2Vec-DBOW is trained with a vector size of $150$, $5$ negative samples, and $50$ epochs, without a minimum term frequency. All explanation and target representations are taken directly from the trained document vectors rather than inferred.

\subsubsection{Lexical Similarity via TF-IDF}

At the lexical level, we represent each explanation using TF-IDF \citep{tf_idf_paper}, encoding documents as sparse vectors whose weights emphasize terms that are frequent within an explanation but rare across the corpus. Under this representation, higher cosine similarity indicates greater overlap in weighted word usage, making this measure sensitive to surface-level vocabulary reuse and word overlap.

The results obtained by utilizing TF-IDF are provided in the heatmap in  Figure~\ref{fig:tfidf_cosine}. Overall, lexical similarity remained relatively low across annotation systems, indicating substantial variation in word choice. 
Indeed, the highest score of $0.55$ was obtained by executing the Two-Stage Prompt at the most deterministic setting, while intra-system similarity decreased sharply once \texttt{temperature} exceeded $0.1$. Notably, inter-system similarity between explanations generated by the two prompt formats exhibited a $0.21$ decline, despite utilizing a \texttt{temperature} of $0$, suggesting that the inclusion of audio-specific terminology substantially alters word usage. These modest scores suggest that, although explanations within the same annotation system often reused some vocabulary, surface-level language varied substantially across systems, particularly as audio-specific terminology and higher stochasticity were introduced.

\subsubsection{Structural Similarity via Doc2Vec-DBOW}

To model structural and topical characteristics, we next analyze explanation similarity using Doc2Vec-DBOW \citep{doc2vec}. This method learns dense document embeddings by predicting words from document-level vectors and thus reflects broader co-occurrence structure. As such, higher similarity suggests that two explanations share similar patterns of word distribution and topical content, even if their exact lexical realizations differ.

\begin{figure*}[!t]
\centering
\subfloat[TF-IDF]{%
    \includegraphics[width=.83\linewidth]{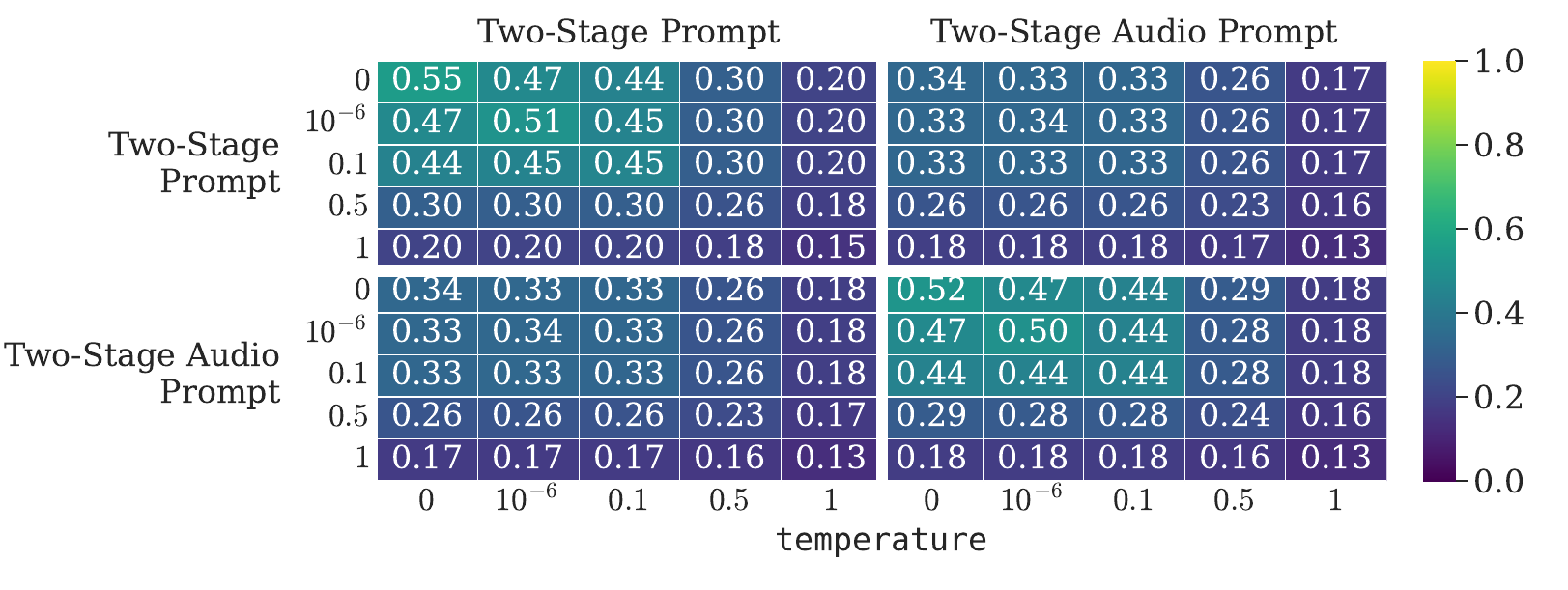}%
    \label{fig:tfidf_cosine}%
}\\[-0.5pt]
\subfloat[Doc2Vec-DBOW]{%
    \includegraphics[width=.83\linewidth]{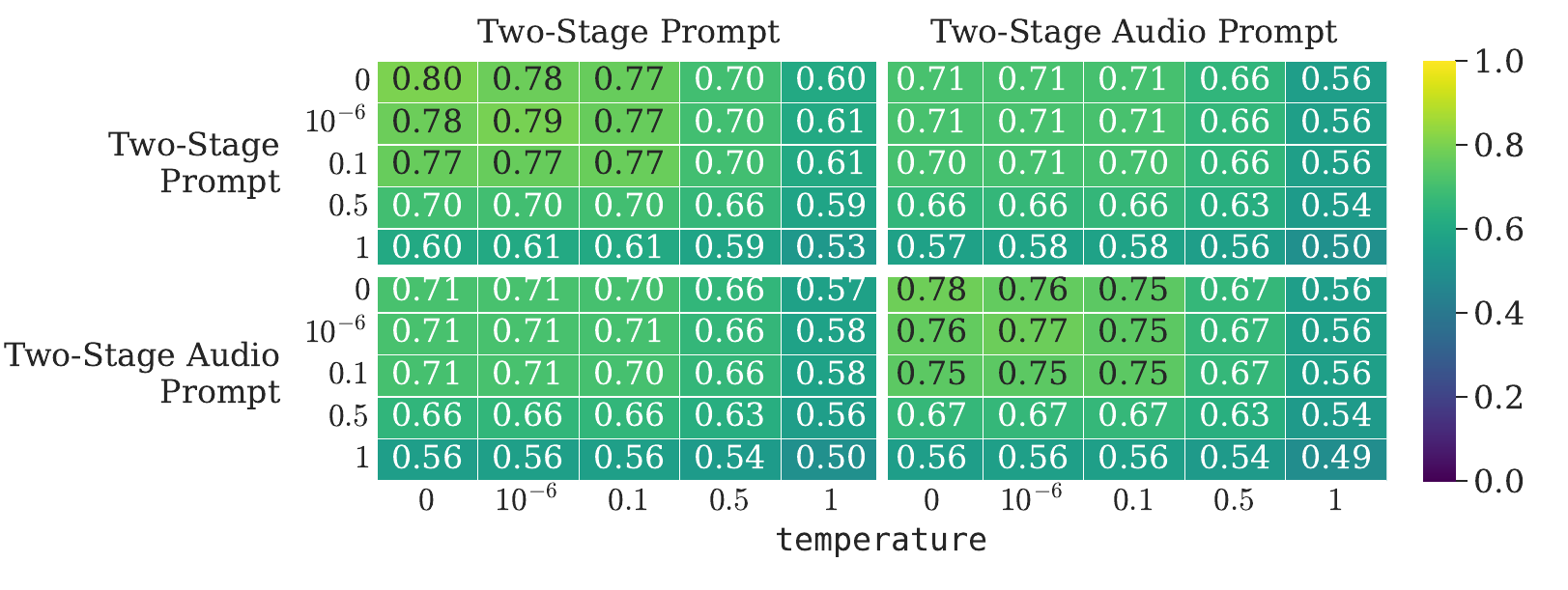}%
    \label{fig:d2v-dbow_cosine}%
}\\[-0.5pt]
\subfloat[Sentence-BERT]{%
    \includegraphics[width=.83\linewidth]{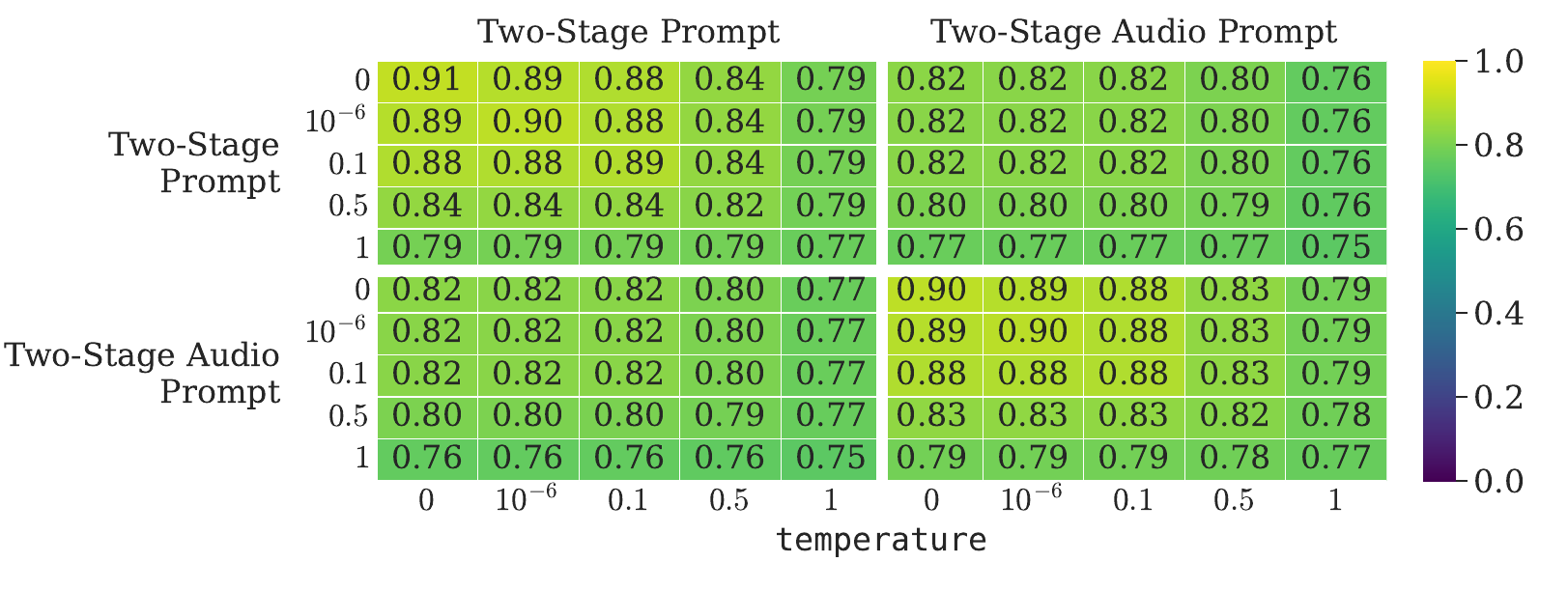}%
    \label{fig:sbert_cosine}%
}

\caption{\textbf{Heatmaps of GPT-4o explanation similarity across three representation types.} Intra-system (diagonal) and inter-system (off-diagonal) comparisons of (a) lexical similarity based on TF-IDF, (b) structural similarity based on Doc2Vec-DBOW embeddings, and (c) semantic similarity based on Sentence-BERT embeddings.} 
\label{fig:explanation_similarity}
\end{figure*}

As shown in Figure~\ref{fig:d2v-dbow_cosine}, Doc2Vec-DBOW obtained considerably higher similarity values than TF-IDF over all comparisons. The similarity scores remained moderately stable across prompt types at lower temperatures, with minimal intra-system differences of $0.02$ to $0.04$, yet also exhibited notable declines at higher temperature values. However, comparing the two prompt formats against each other resulted in drops of $0.09$ and $0.07$ from the Two-Stage Prompt's intra-system scores at \texttt{temperature} values of $0$ and $0.1$, respectively.  Most notably, the lowest score of $0.49$, obtained when executing the Two-Stage Audio Prompt at a \texttt{temperature} of $1.0$, was roughly equivalent to the maximum scores obtained via TF-IDF. This further reinforces that, even when lexical choices vary significantly, the underlying structural organization and topical content of the explanations remain relatively stable across annotation systems.

\subsubsection{Semantic Similarity via SBERT}

Finally, we investigate semantic stability using SBERT \citep{sentbert}, which is fine-tuned on natural language inference and semantic textual similarity tasks such that texts with similar meanings lie close together in the embedding space. Cosine similarity between these embeddings therefore reflects the semantic relatedness of two explanations, even under substantial lexical or structural variation. Specifically, we use the pre-trained \texttt{all-\allowbreak mpnet-\allowbreak base-\allowbreak v2} model from the \texttt{sentence-transformers} library. As this model encodes at most $384$ tokens, longer inputs are divided into overlapping windows of $384$ tokens with a stride of $192$, and the resulting window embeddings are averaged to obtain a single representation.

Figure~\ref{fig:sbert_cosine} shows cosine similarities computed with respect to the SBERT representations. Intra-system scores were relatively stable across prompt types while decreasing only gradually as the \texttt{temperature} parameter increased, reflecting sustained semantic stability despite the surface-level lexical and structural changes depicted in our previous analyses. In contrast, inter-system comparisons between prompt types at the same stochasticity level exhibited a more pronounced reduction in similarity, particularly at more deterministic settings (e.g., the decrease of $0.09$ at \texttt{temperature} $0$). This disparity diminished as the LLM became less deterministic, suggesting that the semantic diversity introduced at higher levels of output variability potentially encompasses or overlaps with the variation induced by including audio features. 
Overall, these results demonstrate that while GPT-$4$o exhibited substantial lexical and structural variability across annotation systems, the core semantic content remained comparatively stable.

\subsection{Annotation–Explanation Correlation}
\label{sec:exp_results:annotation_explanation_correlation}

\begin{table*}[!t]
\caption{Intra-system annotation agreement and reliability, explanation similarity, and uncontrolled continuations (failures) for each GPT-$4$o annotation system. Each system comprises $12{,}279$ generations, i.e., three responses for each of the $4{,}093$ utterances.}
\label{tab:gpt4o_overview}
\centering
\renewcommand{\arraystretch}{1.2}
\setlength{\tabcolsep}{4pt}
\begin{adjustbox}{max width=\textwidth}
\begin{tabular}{cc ccc ccc c}
\toprule
\multicolumn{2}{c}{\textbf{Annotation System}} 
  & \multicolumn{2}{c}{\makecell{\textbf{Overall-}\\\textbf{Intensity}}} 
  & \makecell{\textbf{Overall-}\\\textbf{Emotion}} 
  & \multicolumn{3}{c}{\makecell{\textbf{Explanation}\\\textbf{Similarity}}} 
  & \multirow{2}{*}[-1.5ex]{\textbf{Failures}} \\
\cmidrule(lr){1-2}\cmidrule(lr){3-4}\cmidrule(lr){5-5}\cmidrule(lr){6-8}
\textit{Prompt} & \texttt{temperature} 
  & \textit{ORD} & \textit{$\alpha$} & \textit{$\alpha$} 
  & \textit{TF-IDF} & \makecell{\textit{Doc2Vec-}\\\textit{DBOW}} & \textit{SBERT} & \\
\midrule
\multirow{5}{*}{Two-Stage}   
  & 0         & 0.98 & 0.91 & 0.88 & 0.55 & 0.80 & 0.91 & 0 \\
  & $10^{-6}$ & 0.98 & 0.91 & 0.88 & 0.51 & 0.79 & 0.90 & 0 \\
  & 0.1       & 0.98 & 0.90 & 0.87 & 0.45 & 0.77 & 0.89 & 0 \\
  & 0.5       & 0.94 & 0.75 & 0.70 & 0.26 & 0.66 & 0.82 & 0 \\
  & 1.0       & 0.89 & 0.59 & 0.53 & 0.15 & 0.53 & 0.77 & 3 \\[4pt]
\cdashline{1-9}
\noalign{\vspace{4pt}}
\multirow{5}{*}{\shortstack{Two-Stage\\Audio}} 
  & 0         & 0.98 & 0.91 & 0.87 & 0.52 & 0.78 & 0.90 & 0 \\
  & $10^{-6}$ & 0.98 & 0.91 & 0.88 & 0.50 & 0.77 & 0.90 & 0 \\
  & 0.1       & 0.97 & 0.89 & 0.85 & 0.44 & 0.75 & 0.88 & 0 \\
  & 0.5       & 0.94 & 0.74 & 0.68 & 0.24 & 0.63 & 0.82 & 0 \\
  & 1.0       & 0.89 & 0.57 & 0.50 & 0.13 & 0.49 & 0.77 & 6 \\
\bottomrule
\end{tabular}
\end{adjustbox}
\end{table*}

We now quantify the extent to which explanation similarity aligns with annotation reliability across the annotation systems summarized in Table~\ref{tab:gpt4o_overview}. To this end, we compute the correlation between cosine similarity scores calculated against representations generated by TF-IDF, Doc2Vec-DBOW, and SBERT, and both ordinal similarity and $\alpha$ at the overall-intensity level. Given the bounded nature of each metric and the potential non-linear relationship shared between them, we compute Spearman's rank correlation \citep{spearmans} at both the intra-system and inter-system levels.

This component of our investigation allows us to assess whether systems that produce more consistent explanations also exhibit higher agreement in their emotion labels, and, in the case of $\alpha$, whether stable explanations align with more reliable label assignment. 
At the intra-system level, this analysis relates the agreement among a system's repeated annotations to the similarity among their accompanying explanations. When performed globally, each observation instead corresponds to a pair of annotation systems, and because the same system appears in multiple pairs, these observations are not independent.

\begin{figure*}[!t]
\centering
  \includegraphics[width=.83\linewidth]{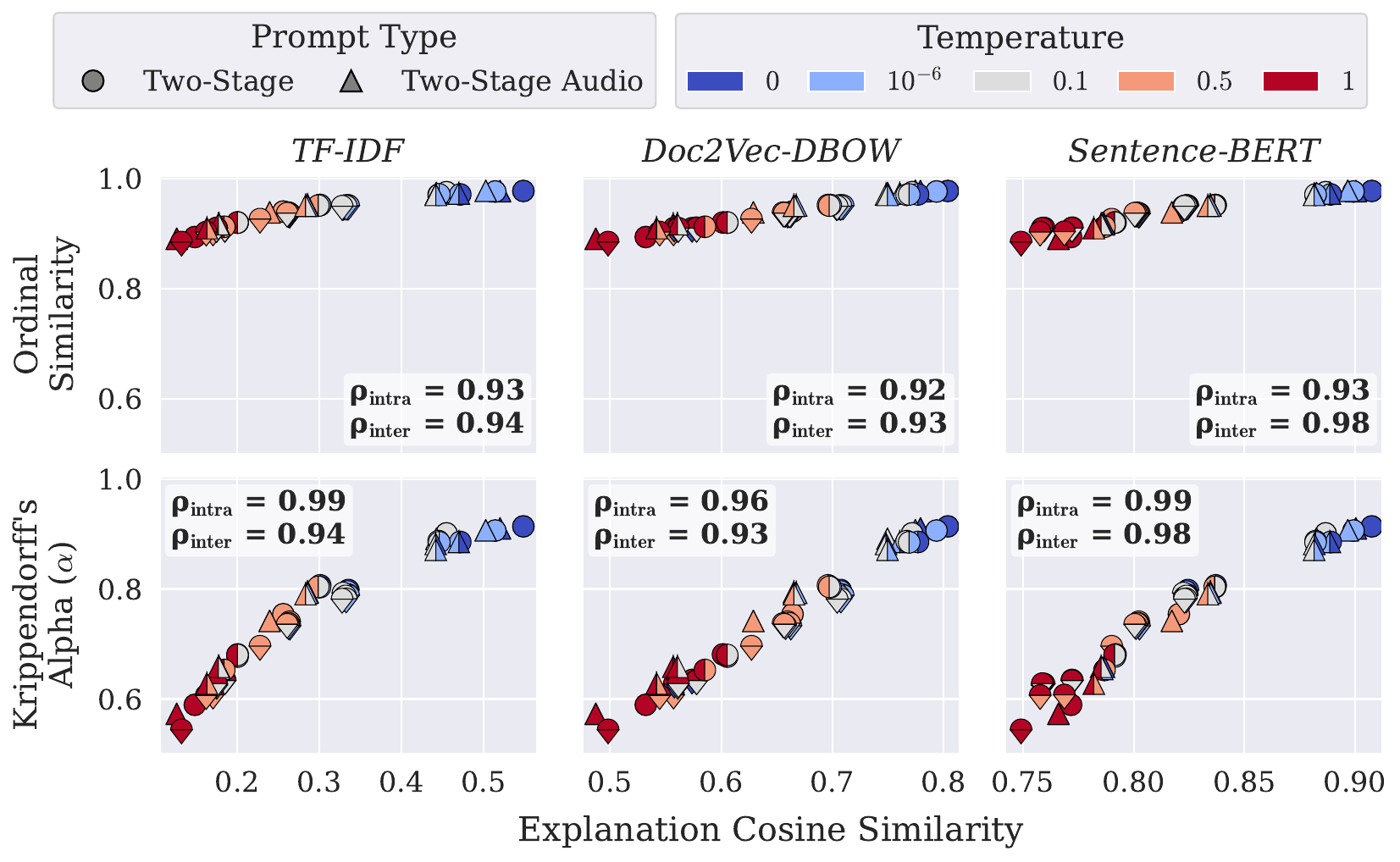}
  \caption{\textbf{Comparison of GPT-4o annotation reliability and explanation similarity.} Scatter plots of ordinal similarity and Krippendorff's Alpha~($\alpha$) against explanation cosine similarity derived from TF-IDF, Doc2Vec-DBOW, and Sentence-BERT embeddings, with Spearman's rank correlation coefficient~$\rho$ reported for intra- and inter-system comparisons. Single markers represent intra-system comparisons, while hybrid markers combine the shape and color of each system in an inter-system pair.}
  \label{fig:correlation_analysis}
\end{figure*}

Figure~\ref{fig:correlation_analysis} summarizes the correlations between explanation similarity and annotation consistency across all metric combinations. All three embedding methods exhibited positive correlations with annotation reliability. Across all metric combinations and system-level comparisons, Spearman correlation coefficients ranged from $0.92$ to $0.99$, with the lowest value obtained for Doc2Vec-DBOW in comparison to ordinal similarity and the highest for both TF-IDF and SBERT in comparisons to $\alpha$, each in the intra-system case. Inter-system correlations were comparable to or higher than their intra-system counterparts for ordinal similarity, and slightly lower for $\alpha$. 

In aggregate, these results suggest that both superficial similarity, such as word usage and topical patterns, and deeper semantic coherence in model justifications co-vary with annotation reliability at the system level. However, both explanation similarity and annotation reliability decline as \texttt{temperature} increases, as seen in Table~\ref{tab:gpt4o_overview}, and these correlations therefore largely reflect a shared dependence on output determinism. As such, they do not show that explanation consistency carries information independent of label agreement, and they pertain to the reliability of the annotations rather than their accuracy.

\subsubsection{Utterance-Level Association}
\label{sec:exp_results:within_configuration}

\begin{table}[!t]
\caption{Kendall's $\tau_b$ between per-utterance label agreement and masked explanation consistency within each GPT-$4$o annotation system, with $95\%$ confidence intervals obtained from a call-level bootstrap.}
\label{tab:gpt4o_within_configuration}
\centering
\renewcommand{\arraystretch}{1.2}
\setlength{\tabcolsep}{8pt}
\begin{tabular}{cc cc}
\toprule
\multicolumn{2}{c}{\textbf{Annotation System}} 
  & \multicolumn{2}{c}{\textbf{Kendall's $\boldsymbol{\tau_b}$}} \\
\cmidrule(lr){1-2}\cmidrule(lr){3-4}
\textit{Prompt} & \texttt{temperature} & \textit{Estimate} & \textit{$95\%$ CI} \\
\midrule
\multirow{5}{*}{Two-Stage}   
  & 0         & 0.193 & $[\phantom{-}0.169, 0.217]$ \\
  & $10^{-6}$ & 0.162 & $[\phantom{-}0.140, 0.184]$ \\
  & 0.1       & 0.123 & $[\phantom{-}0.100, 0.145]$ \\
  & 0.5       & 0.045 & $[\phantom{-}0.024, 0.065]$ \\
  & 1.0       & 0.046 & $[\phantom{-}0.025, 0.067]$ \\%[4pt]
\noalign{\vspace{4pt}}
\cdashline{1-4}
\noalign{\vspace{4pt}}
\multirow{5}{*}{\shortstack{Two-Stage\\Audio}} 
  & 0         & 0.171 & $[\phantom{-}0.149, 0.193]$ \\
  & $10^{-6}$ & 0.152 & $[\phantom{-}0.129, 0.175]$ \\
  & 0.1       & 0.127 & $[\phantom{-}0.103, 0.149]$ \\
  & 0.5       & 0.031 & $[\phantom{-}0.008, 0.053]$ \\
  & 1.0       & 0.008 & $[-0.015, 0.031]$ \\
\bottomrule
\end{tabular}
\end{table}

To examine whether explanation consistency carries information beyond this shared dependence on \texttt{temperature}, we relate the two measures across utterances within each of the ten GPT-$4$o annotation systems. For each utterance, label agreement is the mean pairwise ordinal similarity, defined in Section~\ref{sec:exp_results:agreement_reliability}, across its three responses, and explanation consistency is the mean pairwise SBERT cosine similarity across the corresponding explanations. Because each explanation justifies the labels it accompanies, every emotion name and intensity term is first replaced with a single placeholder token, such that explanation similarity does not simply restate label agreement. We summarize the relationship using Kendall's $\tau_b$ \citep{kendall1945treatment}, which accommodates the heavy ties in annotation agreement, with $95\%$ confidence intervals obtained from $2{,}000$ bootstrap resamples of earnings calls. 
Details of the masking procedure are provided in \ref{appendix:within_configuration:procedure}.

Table~\ref{tab:gpt4o_within_configuration} shows that $\tau_b$ was positive in all ten annotation systems. It was largest at \texttt{temperature} values of $0.1$ or below, where it ranged from $0.12$ to $0.19$, and did not exceed $0.05$ at higher temperatures. The confidence intervals excluded zero in every system except the Two-Stage Audio Prompt at a \texttt{temperature} of $1.0$. The association is therefore consistent but weak, particularly at higher temperatures.

At \texttt{temperature} values of $0.1$ or below, masked explanation consistency still varied when all three responses assigned identical labels, with standard deviations of $0.06$ to $0.07$. Explanations therefore differed across responses even when their labels did not. Masking emotion and intensity terms did not remove the association in any annotation system. Explanation consistency at a low \texttt{temperature} of $0.1$ did not, however, help predict whether an utterance's annotations differed between two higher \texttt{temperature} values once label agreement was accounted for, as detailed in \ref{appendix:within_configuration:prediction}. Taken together, these results indicate that explanation consistency is an internal diagnostic that co-varies, weakly but consistently, with label agreement within fixed configurations, while adding no detectable information beyond that agreement about whether annotations change at higher temperatures.

\subsection{Explanation Grounding and Relevance}
\label{sec:exp_results:explanation_quality}

The next phase of our investigation focuses on the grounding and relevance of the LLM-generated explanations, measured as their similarity to the input, the task, and the predicted annotations. Whereas related generative tasks in NLP (e.g., summarization) typically rely on reference samples to evaluate the quality of model-generated outputs, our experiments lack gold-standard reference explanations, necessitating an unsupervised evaluation strategy. 
However, as documented in \ref{appendix:exp_quality:length}, the prompts are substantially longer than the explanations, and because representations of longer texts tend to dilute content relevant to shorter segments, direct comparisons of their respective text embeddings can be unreliable.

As such, we compare each explanation to three progressively enriched prompt-derived targets to obtain a more focused view of explanation grounding. As summarized in Table~\ref{tab:utterance_configurations}, these target components capture different aspects of relevance and grounding: the \textit{utterance}, which also includes audio feature information for those systems using the Two-Stage Audio Prompt; the \textit{task instructions}, which incorporate the full set of candidate emotions and intensities in addition to the utterance itself; and the \textit{utterance \& predicted annotations}, which comprise both the utterance with the selected emotion labels and their intensity levels. 

\begin{table}[!t]
\caption{Intended role of the comparison targets used in the explanation grounding and relevance analysis.}
\label{tab:utterance_configurations}
\centering
\renewcommand{\arraystretch}{1.2}
\newcolumntype{L}[1]{>{\raggedright\arraybackslash}p{#1}}
\newcommand{\labelcolwidth}{0.36\textwidth}
\newcommand{\intensitycolwidth}{0.575\textwidth}
\begin{tabular}{ll}%{L{\labelcolwidth} L{\intensitycolwidth}}
\toprule
\textbf{Target Component} & \textbf{Represented Content} \\
\midrule
Utterance (\& Audio Features)         & Textual (and acoustic) input information. \\[4pt]
\cdashline{1-2}
\noalign{\vspace{4pt}}
Task Instructions                     & Task definition and label space. \\[4pt]
\cdashline{1-2}
\noalign{\vspace{4pt}}
Annotations (Emotions \& Intensities) & Specific labels assigned to the utterance. \\
\bottomrule
\end{tabular}
\end{table}

\begin{figure*}[!t]
\centering
  \includegraphics[width=.83\linewidth]{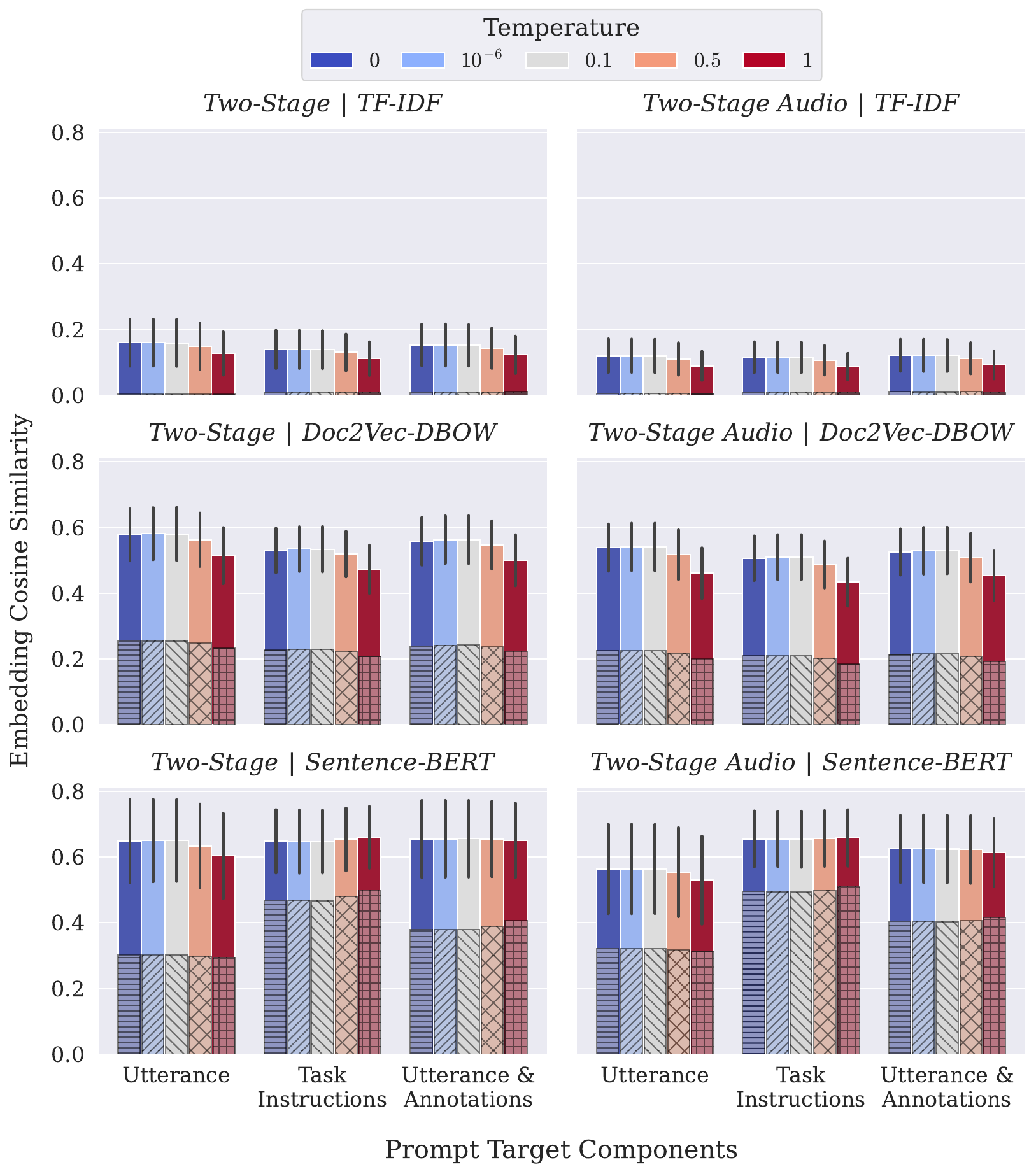}
  \caption{\textbf{Explanation grounding for GPT-4o.} Comparison between model-generated explanations and prompt-derived target components across annotation systems via cosine similarity under all three embedding methods, with baseline comparisons depicted in the hashed regions and error bars denoting standard deviation across evaluation pairs.}
  \label{fig:explanation_quality}
\end{figure*}

We employ the full suite of embedding methods discussed previously, namely, TF-IDF, Doc2Vec-DBOW, and SBERT (\texttt{all-mpnet-base-v2}), to quantify the degree of similarity and capture alignment across multiple linguistic dimensions.
To contextualize the resulting similarity scores, we additionally construct ten baseline targets per explanation by sampling utterances from unrelated earnings calls, explicitly excluding any utterances from the same company to avoid overlap in speaker, discourse, or contextual framing. These baselines provide a reference for how similar explanations would appear to arbitrary financial corpora from the same domain. The results of this analysis are visualized in Figure~\ref{fig:explanation_quality}.

Across all configurations, similarity scores between explanations and their associated target components consistently surpassed baseline comparisons by a substantial margin, indicating that the generated explanations are contextually relevant rather than merely reflecting generic financial discourse. Both TF-IDF and Doc2Vec-DBOW embeddings displayed stable trends across prompt formats and temperature settings. However, these models exhibited a modest decline in similarity, particularly when comparing the Two-Stage Prompt to its audio-augmented variant, and a more pronounced drop as model determinism decreased. For instance, cosine similarity in Doc2Vec-DBOW decreased by approximately $0.10$ between the lowest and highest \texttt{temperature} values. Notably, both models produced comparable similarity scores across prompt components where the utterance served as the primary reference. Doc2Vec-DBOW, in particular, showed a slight decrease in similarity when explanations were compared to the task instructions. This pattern is consistent with explanations that engage with the specific utterance rather than restating the procedural content of the prompt.

In contrast, the SBERT embeddings consistently yielded high similarity scores across most annotation systems, highlighting several noteworthy trends. For both prompt types, similarity to the utterance-only component declined as the LLM became less deterministic, reflecting greater variability in how explanations express the underlying content. This pattern was less evident in the other two targets, where notably the similarity to the task instructions showed a slight increase at \texttt{temperature} values of $0.5$ and $1.0$. Furthermore, while introducing audio information substantially reduced similarity scores with respect to the utterance alone, it had a less severe impact relative to the utterance-annotation target and resulted in a higher similarity when compared to task instructions. 
Finally, similarity scores for the latter two comparisons remained closely aligned across annotation systems, suggesting that explanations consistently cited both the utterance content and the assigned labels. Collectively, these results indicate that GPT-$4$o-generated explanations, particularly at higher temperatures and with audio-augmented prompts, increasingly gravitated toward the framing of the task itself rather than strictly mirroring the utterance alone.

Lastly, while the LLM-generated explanations were generally well grounded and task-consistent, we observed a small number of uncontrolled continuations at the highest \texttt{temperature} setting. We document these hallucination cases and our handling of them in \ref{appendix:exp_quality:hallucinations}.

\subsection{Crowdsourced Preference Study}
\label{sec:exp_results:crowdsourced_quality}

Subsequent to completion of the above analyses, we conducted a crowdsourced preference study to facilitate pairwise comparisons between competing sets of annotations. This component of our study measures relative preference between system outputs, examining whether modest design choices, such as incorporating acoustic features into prompts or varying the \texttt{temperature} parameter, translate into a consistent preference among participants.

As such, for a subset of $50$ earnings calls, we constructed preference surveys in which participants were presented with the audio recording and transcript of an utterance, alongside two candidate multi-label emotion annotation sets shown in a fixed order. 
Participants were instructed to select the label set they deemed most accurate or, if the two label sets were identical, to indicate so. In either scenario, participants who found the label sets unsatisfactory could instead indicate this and provide their own annotation.
The surveys were implemented on Qualtrics \citep{qualtrics} and, following approval by the University of Illinois IRB - Social/Behavioral Board~(IRB00000018), were administered via the university's Accounting Research Lab~(ARL) and Gies Business Research Lab~(GBRL) platforms\footnote{The GBRL and ARL platforms can be accessed via the following link: \url{https://giesgroups.illinois.edu/gbrl/home/}}. Participants were graduate students enrolled in the iMSA, iMSM, and iMBA programs, many of whom are practicing professionals with relevant domain expertise. All participants provided informed consent electronically prior to beginning the survey.

The candidate label sets presented to participants were obtained by majority voting over the three responses generated per utterance by each annotation system. Voting was applied separately to each emotion, such that each emotion was assigned the intensity selected by at least two of the three responses. When all three responses assigned different intensities to the same emotion, the intensity from the first response was retained. This occurred for $19$ of the $1{,}270$ utterances in the preference study, exclusively under the Two-Stage Audio Prompt at a \texttt{temperature} of $1.0$ and for a single emotion in each case, while no such case arose for either system at a \texttt{temperature} of $0.1$. Assigning the median intensity instead would have changed $12$ of these $19$ labels.

Submissions were screened using attention checks and standard quality metrics recorded in Qualtrics to ensure sufficient time and care had been devoted, with at least three high-quality submissions retained for each survey. The attention checks consisted of the utterances with identical label sets, whose counts and response shares are reported in Table~\ref{tab:quality_crowdsourced}. Moreover, to mitigate bias toward or against LLM-produced annotations, participants were not informed that the candidate labels were generated by GPT-$4$o. Additional procedural details, including the submission screening criteria and an example of a survey block, are given in \ref{appendix:crowdsourced_survey}.

\begin{table}[!t]
\caption{Results of the crowdsourced preference study. Both comparisons were evaluated on the same $1{,}270$ utterances, which received $4{,}856$ responses in Comparison 1 and $5{,}217$ in Comparison 2. Response shares are reported separately for utterances where the two systems produced distinct label sets and for utterances where they produced identical label sets, which served as attention checks.}
\label{tab:quality_crowdsourced}
\centering
\ifdefined\NewTblrDashStyle\NewTblrDashStyle{adl}{on 4pt off 4pt}\else\NewDashStyle{adl}{on 4pt off 4pt}\fi
\begin{tblr}{
  colspec = {ll cc cc},
  colsep = 4pt,
  column{1} = {leftsep=0pt},
  column{Z} = {rightsep=0pt},
  stretch = 1.2,
  rowsep = 2pt,
  % vline{3,5} = {2-7}{dash=adl},
  % vline{3,5} = {9-Z}{dash=adl},
  hline{1,Z} = {0.08em},
  hline{2,8,9} = {0.05em},
  hline{11} = {dash=adl},
  cell{1}{3,5} = {c=2}{c},
  cell{2,3}{1} = {c=2}{l},
  cell{2,3}{3,5} = {c=2}{c},
  cell{4,6}{1} = {r=2}{l},
  cell{4-7}{3,5} = {c=2}{c},
  cell{8-14}{1} = {c=2}{l},
  row{1,8} = {font=\bfseries},
  row{3,5} = {belowsep+=4pt},
  row{10} = {belowsep+=2pt},
  row{11} = {abovesep+=2pt},
}
 & & Comparison 1 & & Comparison 2 & \\
\textbf{\# of Distinct Participants} & & $187$ & & $155$ & \\
\textbf{\# of Submissions} & & $191$ & & $207$ & \\
\textbf{System A} & Prompt Type & Two-Stage & & Two-Stage Audio & \\
 & \texttt{temperature} & $0.1$ & & $0.1$ & \\
\textbf{System B} & Prompt Type & Two-Stage Audio & & Two-Stage Audio & \\
 & \texttt{temperature} & $0.1$ & & $1.0$ & \\
Label Sets & & Distinct & Identical & Distinct & Identical \\
\# of Utterances & & $545$ & $725$ & $602$ & $668$ \\
\# of Responses & & $2{,}089$ & $2{,}767$ & $2{,}537$ & $2{,}680$ \\
System A Preferred (\%) & & $44.85$ & $0.18$ & $49.15$ & $0.19$ \\
System B Preferred (\%) & & $46.58$ & $0.07$ & $43.52$ & $0.15$ \\
Both Identical (\%) & & $1.87$ & $91.51$ & $2.25$ & $90.07$ \\
Neither (\%) & & $6.70$ & $8.24$ & $5.08$ & $9.59$ \\
\end{tblr}
\end{table}

The preference study comprises two comparisons, each of which pairs two annotation systems, referred to as System A and System B, whose label sets served as the two candidates shown to participants. The systems paired in each comparison are listed in Table~\ref{tab:quality_crowdsourced}. Relative preference was assessed on the utterances for which the two systems produced distinct label sets. For each comparison, we estimated the probability that System A is selected over System B using a mixed-effects logistic regression with random intercepts for utterance and participant. We refer to this probability as the mixed-effects estimate, where a value of $0.5$ indicates no preference. As this estimate aggregates over participants, we also measured the IRR between participants' responses using the nominal variant of Krippendorff's Alpha~($\alpha$). The model specification and full results, including exact binomial tests and confidence intervals for the IRR values, are provided in \ref{appendix:crowdsourced_survey:analysis}.

\paragraph{Comparison 1 $-$ Prompt Type} Informed by the prior analyses, Comparison 1 focused on the Two-Stage and Two-Stage Audio systems at a low \texttt{temperature} of $0.1$. These systems were selected for their high reliability, as reported in Table~\ref{tab:gpt4o_overview}. Moreover, these annotation systems maintained a degree of interpretive variability, meaning GPT-$4$o was less likely to rely on templated or repetitive phrasing common in more deterministic configurations, while simultaneously avoiding the risk of hallucinations observed in more ``creative" settings. By holding \texttt{temperature} constant and varying only the prompt type, we examined whether adding acoustic features to the prompt affected participants' preferences. The mixed-effects estimate for selecting the Two-Stage system was $0.49$, with a $95\%$ confidence interval of $0.46$ to $0.52$, indicating no reliable preference between the two prompt types. At the level of individual utterances, the nominal $\alpha$ was low, achieving a value of $0.09$.

\paragraph{Comparison 2 $-$ Temperature} Given this result, Comparison 2 retained the Two-Stage Audio Prompt, as its acoustic features provided GPT-$4$o with additional information on which to base its annotations, consistent with participants having access to both the audio recording and transcript of each utterance. As such, only \texttt{temperature} was varied, comparing the low setting of $0.1$ against $1.0$, the highest tested. The mixed-effects estimate for selecting the low-temperature system was $0.53$, with a $95\%$ confidence interval of $0.51$ to $0.55$, indicating a small preference for this system. Similar to the previous comparison, IRR among participants was low, with an $\alpha$ of $0.06$. As System A was always presented first, this preference cannot be separated from the influence of option position.

\subsection{Multi-Model Analysis}
\label{sec:exp_results:generalizability}

\begin{table*}[!t]
\caption{Intra-system annotation agreement and reliability, explanation similarity, and uncontrolled continuations (failures) for each Llama $3.3$ and Claude Sonnet $4.6$ annotation system, computed over the same utterances as Table~\ref{tab:gpt4o_overview}.}
\label{tab:multimodel_overview}
\centering
\renewcommand{\arraystretch}{1.2}
\setlength{\tabcolsep}{4pt}
\begin{adjustbox}{max width=\textwidth}
\begin{tabular}{ccc ccc ccc c}
\toprule
\multicolumn{3}{c}{\textbf{Annotation System}} 
  & \multicolumn{2}{c}{\makecell{\textbf{Overall-}\\\textbf{Intensity}}} 
  & \makecell{\textbf{Overall-}\\\textbf{Emotion}} 
  & \multicolumn{3}{c}{\makecell{\textbf{Explanation}\\\textbf{Similarity}}} 
  & \multirow{2}{*}[-1.5ex]{\textbf{Failures}} \\
\cmidrule(lr){1-3}\cmidrule(lr){4-5}\cmidrule(lr){6-6}\cmidrule(lr){7-9}
\textit{Model} & \textit{Prompt} & \texttt{temperature} 
  & \textit{ORD} & \textit{$\alpha$} & \textit{$\alpha$} 
  & \textit{TF-IDF} & \makecell{\textit{Doc2Vec-}\\\textit{DBOW}} & \textit{SBERT} & \\
\midrule
\multirow{4}{*}{\shortstack{Llama\\$3.3$}}
  & \multirow{2}{*}{Two-Stage}                     & 0.1 & 0.99 & 0.95 & 0.94 & 0.68 & 0.68 & 0.90 & 0 \\
  &                                                & 1.0 & 0.98 & 0.92 & 0.91 & 0.59 & 0.59 & 0.86 & 0 \\
  & \multirow{2}{*}{\shortstack{Two-Stage\\Audio}} & 0.1 & 0.99 & 0.94 & 0.93 & 0.61 & 0.60 & 0.89 & 0 \\
  &                                                & 1.0 & 0.98 & 0.90 & 0.86 & 0.52 & 0.52 & 0.85 & 0 \\[4pt]
\cdashline{1-10}
\noalign{\vspace{4pt}}
\multirow{4}{*}{\shortstack{Claude\\Sonnet $4.6$}}
  & \multirow{2}{*}{Two-Stage}                     & 0.1 & 0.99 & 0.95 & 0.95 & 0.71 & 0.74 & 0.93 & 0 \\
  &                                                & 1.0 & 0.98 & 0.93 & 0.92 & 0.57 & 0.62 & 0.89 & 0 \\
  & \multirow{2}{*}{\shortstack{Two-Stage\\Audio}} & 0.1 & 0.99 & 0.96 & 0.95 & 0.69 & 0.70 & 0.93 & 0 \\
  &                                                & 1.0 & 0.98 & 0.93 & 0.92 & 0.55 & 0.58 & 0.90 & 0 \\
\bottomrule
\end{tabular}
\end{adjustbox}
\end{table*}

\begin{figure*}[!t]
\centering
  \includegraphics[width=.83\linewidth]{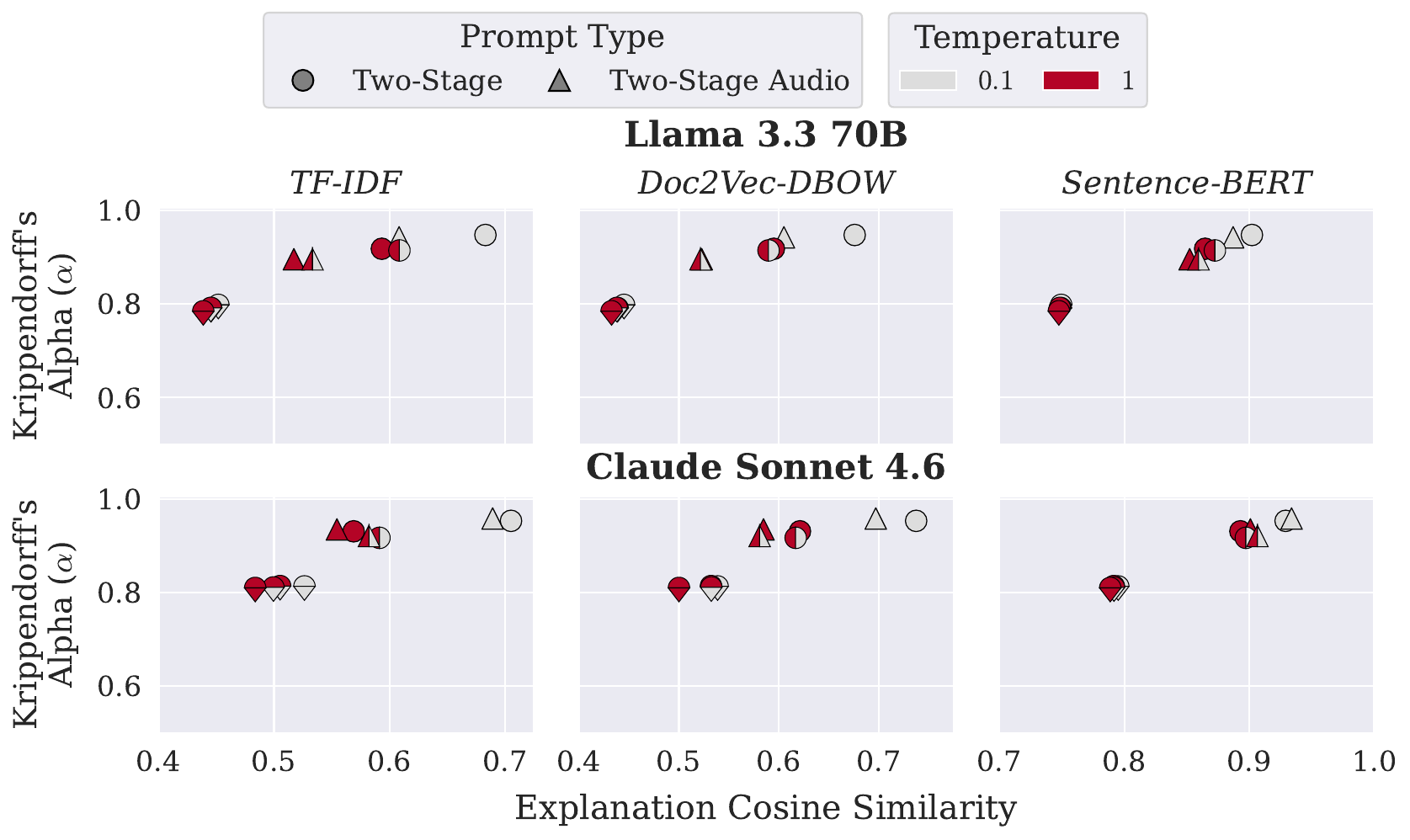}
  \caption{\textbf{Annotation reliability and explanation similarity for Llama 3.3 and Claude Sonnet 4.6.} Scatter plots of Krippendorff's Alpha~($\alpha$) against explanation cosine similarity derived from TF-IDF, Doc2Vec-DBOW, and Sentence-BERT embeddings, shown across prompt types and temperature conditions. Within each model, single markers represent intra-system comparisons, while hybrid markers combine the shape and color of each system in an inter-system pair.}
  \label{fig:multi-model_correlation_analysis}
\end{figure*}

The analyses presented thus far evaluate the framework exclusively through the lens of GPT-$4$o. However, given that LLMs are continuously developed and superseded, a practical annotation evaluation framework should not be bound to a single model family. To assess whether the core patterns established in the preceding sections transfer, we conduct a supplementary study using two additional instruction-tuned LLMs, namely, Llama $3.3$ (\texttt{Llama-3.3-70B-Instruct}) and Claude Sonnet $4.6$ (\texttt{claude-sonnet-4-6}).  Critically, the goal of this study is not to replicate GPT-$4$o's specific annotation outputs. As established, no ground truth or gold standard exists for this subjective task, and exact cross-model agreement is neither expected nor the appropriate benchmark. The aim of this study is to assess whether the framework transfers to new models, examining whether explanation consistency continues to track annotation reliability directionally and whether the model-generated rationales remain grounded in the task context and relevant to the data, both of which underpin their use as output-level diagnostics.

The study spans the four configurations summarized in Table~\ref{tab:multimodel_overview}, applying the Two-Stage Prompt and the Two-Stage Audio Prompt, each at \texttt{temperature} values of $0.1$ and $1.0$. The substantive content of both prompts was held identical to that used in the GPT-$4$o analysis, with structural adaptations to delimiter conventions, message roles, and output-format handling made to conform to each model's input requirements, as summarized in Table~\ref{tab:prompt_adaptations}.\footnote{Unlike GPT-$4$o, which allowed for native structured-response formatting enforcement, neither Llama $3.3$ nor Claude Sonnet $4.6$ offered this feature under the Azure deployments used.} For both Llama $3.3$ and Claude Sonnet $4.6$, a \texttt{temperature} of $1.0$ is the highest supported under the Azure deployments used, whereas for GPT-$4$o it falls at the midpoint of the supported range. The two conditions therefore correspond to the low and highest supported temperatures for the new models.
The system-level results are assessed qualitatively against the directional patterns identified under the GPT-$4$o analysis, with formal correlation coefficients not reported given the limited number of configurations. 
For full details regarding the configurations of Llama $3.3$ and Claude Sonnet $4.6$, any adaptations made in this study, and extended results, refer to \ref{appendix:generalizability}.

\subsubsection{Annotation Reliability and Explanation Consistency}

Mirroring the structure of our earlier analysis, we examine the system-level relationship between explanation cosine similarity, across TF-IDF, Doc2Vec-DBOW, and SBERT embeddings, and annotation IRR via $\alpha$ for both models. As shown in Figure~\ref{fig:multi-model_correlation_analysis}, configurations for both Llama $3.3$ and Claude Sonnet $4.6$, when executed at \texttt{temperature} $0.1$, occupied regions of higher explanation similarity and higher reliability. This stability decreased when model stochasticity increased, signifying a relationship that held across both prompt types and all three embedding methods, directionally consistent with the pattern established in the GPT-$4$o analysis. 

\begin{table}[!t]
\caption{Kendall's $\tau_b$ between per-utterance label agreement and masked explanation consistency within each Llama $3.3$ and Claude Sonnet $4.6$ annotation system, with $95\%$ confidence intervals obtained from a call-level bootstrap.}
\label{tab:multimodel_within_configuration}
\centering
\renewcommand{\arraystretch}{1.2}
\setlength{\tabcolsep}{8pt}
\begin{tabular}{ccc cc}
\toprule
\multicolumn{3}{c}{\textbf{Annotation System}} 
  & \multicolumn{2}{c}{\textbf{Kendall's $\boldsymbol{\tau_b}$}} \\
\cmidrule(lr){1-3}\cmidrule(lr){4-5}
\textit{Model} & \textit{Prompt} & \texttt{temperature} & \textit{Estimate} & \textit{$95\%$ CI} \\
\midrule
\multirow{4}{*}{\shortstack{Llama\\$3.3$}}
  & \multirow{2}{*}{Two-Stage}                     & 0.1 & 0.117 & $[0.094, 0.138]$ \\
  &                                                & 1.0 & 0.100 & $[0.073, 0.125]$ \\
  & \multirow{2}{*}{\shortstack{Two-Stage\\Audio}} & 0.1 & 0.088 & $[0.063, 0.112]$ \\
  &                                                & 1.0 & 0.110 & $[0.086, 0.135]$ \\
\noalign{\vspace{4pt}}
\cdashline{1-5}
\noalign{\vspace{4pt}}
\multirow{4}{*}{\shortstack{Claude\\Sonnet $4.6$}}
  & \multirow{2}{*}{Two-Stage}                     & 0.1 & 0.160 & $[0.137, 0.183]$ \\
  &                                                & 1.0 & 0.038 & $[0.014, 0.061]$ \\
  & \multirow{2}{*}{\shortstack{Two-Stage\\Audio}} & 0.1 & 0.139 & $[0.118, 0.159]$ \\
  &                                                & 1.0 & 0.042 & $[0.017, 0.066]$ \\
\bottomrule
\end{tabular}
\end{table}

\paragraph{Utterance-Level Association} We next examine whether the utterance-level association observed for GPT-$4$o in Section~\ref{sec:exp_results:within_configuration} extends to both models. As shown in Table~\ref{tab:multimodel_within_configuration}, $\tau_b$ was positive in all eight annotation systems, with confidence intervals excluding zero in each, and it decreased at the highest supported \texttt{temperature} for Claude Sonnet $4.6$ but not for Llama $3.3$. As with GPT-$4$o, masked explanation consistency still varied when all three responses assigned identical labels at a \texttt{temperature} of $0.1$, with standard deviations of $0.03$ to $0.07$. The positive association observed for GPT-$4$o therefore holds for both models within the tested configurations, although its magnitude depends on the model and \texttt{temperature}. The masked terms, estimates under alternative similarity measures and company-level resampling, and a regression pooled across all three models are provided in \ref{appendix:within_configuration}.

\subsubsection{Explanation Grounding and Relevance}

\begin{figure*}[!t]
\centering
  \includegraphics[width=.83\linewidth]{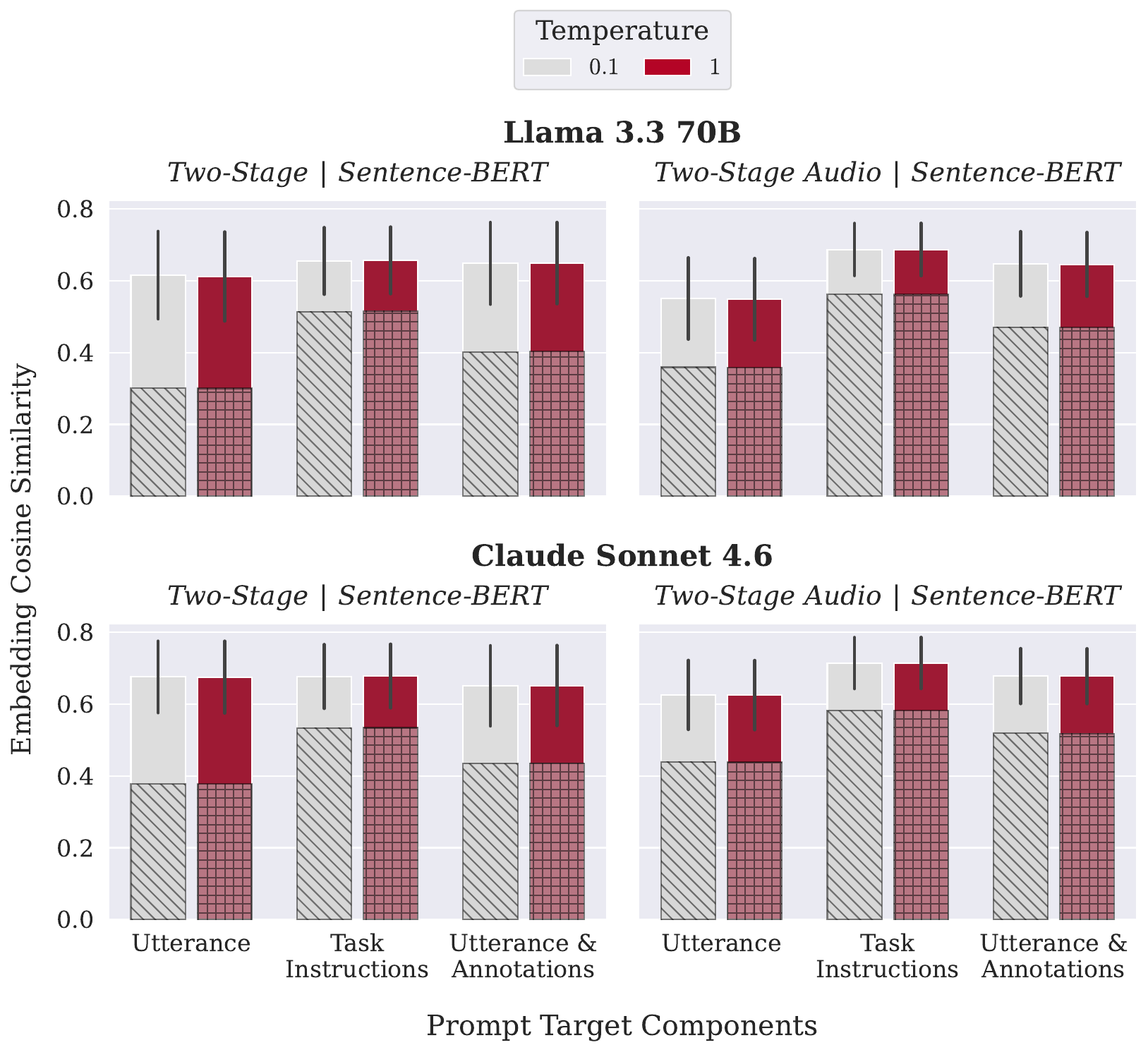}
  \caption{\textbf{Semantic explanation grounding for Llama 3.3 and Claude Sonnet 4.6.} Comparison between model-generated explanations and prompt-derived target components across annotation systems via cosine similarity under Sentence-BERT embeddings, with baseline comparisons depicted in the hashed regions and error bars denoting standard deviation across evaluation pairs.}
  \label{fig:multi-model_explanation_quality}
\end{figure*}

We further examine the model-generated rationales, employing SBERT to assess their grounding and relevance in relation to three prompt target components, as defined in Table~\ref{tab:utterance_configurations}. As shown in Figure~\ref{fig:multi-model_explanation_quality}, explanation similarity to each target component remained consistent across both temperature conditions for both models within each prompt type, in contrast to the temperature-dependent decline observed in the GPT-$4$o analysis. Comparing the two prompt types, similarity to the utterance component decreased under the Two-Stage Audio Prompt, as with GPT-$4$o, while similarity to the task instructions and utterance-annotation targets  showed a modest increase. This was especially apparent with regard to the task instructions comparison, which exhibited the most pronounced gain. Across corresponding system-level configurations, explanation similarity scores were largely comparable between the two models, though Claude Sonnet $4.6$ exhibited marginally higher grounding scores across the majority of the comparisons.

Alongside the lexical and structural analyses in \ref{appendix:generalizability:grounding}, a meaningful divergence emerges. Under the Two-Stage Audio Prompt, TF-IDF and Doc2Vec-based similarity to all prompt-derived target components declined, yet SBERT-based similarity to task instructions and utterance-annotation composites remained stable or increased, with only utterance-level alignment declining modestly. This pattern suggests that audio-augmented prompting induces surface variation in the rationales while leaving their grounding in the annotation task and underlying utterances largely intact.

\section{Discussion}
\label{sec:discussion}

In this study, we conducted a comprehensive evaluation of GPT-$4$o as an annotator for financial emotion labels, examining ten annotation configurations derived from two prompt formats and five temperature settings. 
Our agreement and reliability results, both at the overall-intensity level and in the additional analyses reported in \ref{appendix:agreement}, showed that, at low temperature, GPT-$4$o's labels were highly reliable across repeated responses, with strong intra-system ordinal similarity and high Krippendorff’s Alpha for both the Two-Stage and audio-augmented prompts. As temperature increased, reliability declined, with pronounced drops in cross-system agreement and in the stability of fine-grained intensity judgments, despite ordinal similarity remaining uniformly high. Collectively, these findings highlight a trade-off between output diversity and stability in generative annotation systems.

To deepen this analysis, we examined GPT-$4$o-generated explanations along lexical, structural, and semantic dimensions. Although the explanations varied considerably in wording and structure across annotation systems, especially as temperature increased and audio information was incorporated, their meaning was largely preserved, with high intra-system SBERT similarity even at moderately stochastic settings. 
Moreover, explanation similarity, regardless of the underlying text representation method, co-varied with annotation consistency and reliability at the system level, though largely through a shared dependence on \texttt{temperature}. Within fixed configurations of all three models, explanation consistency nevertheless showed a weak but consistent positive association with label agreement that persisted after masking emotion and intensity terms. Pooled across these configurations, a one-standard-deviation increase in explanation consistency corresponded to a $0.12$ standard-deviation increase in annotation agreement after controlling for utterance, explanation, and label characteristics, as detailed in \ref{appendix:within_configuration:regression}. Explanation consistency therefore serves as an internal diagnostic of output stability rather than evidence of annotation accuracy.

Our grounding analysis further showed that similarity scores with respect to utterance-, task-, and emotion annotation-based targets consistently exceeded baselines drawn from unrelated financial discourse, indicating that GPT-$4$o-generated explanations are not merely generic financial text.
While lexical and structural similarity declined as temperature increased and audio features were introduced, semantic similarity remained high, particularly with respect to task instructions and utterance-annotation composites. 
The small number of hallucination cases, as summarized in \ref{appendix:exp_quality:hallucinations}, all arose at the highest tested \texttt{temperature} setting, indicating that uncontrolled output remains a practical caveat under highly stochastic configurations.

A crowdsourced preference study with participants drawn from domain-relevant professional graduate programs measured relative preference between the label sets of competing annotation systems over two comparisons. The results indicated no reliable preference between the two prompt types and a small preference for the low-temperature system that cannot be separated from option position. Although the two systems in the second comparison differed considerably in reliability, the preference between them was small, suggesting that the two measures capture distinct properties.
IRR among participants was also low, which is consistent with both the subjectivity of the task \citep{kaikaus2} and its difficulty, with the two label sets most often differing in a single emotion by one intensity level, as detailed in \ref{appendix:crowdsourced_survey:design}.

Finally, the multi-model analysis showed that the directional patterns observed for GPT-$4$o transfer to Llama $3.3$ and Claude Sonnet $4.6$ within the tested configurations. The evaluation rests on two criteria, the preservation of the positive association between explanation consistency and annotation reliability and the grounding of model-generated rationales in the task and underlying data.
Both criteria held, as semantic grounding was preserved despite surface-level structural variation under the Two-Stage Audio Prompt, and intra-system explanation similarity declined at the highest supported temperature without a corresponding loss of grounding. 
This is consistent with higher temperatures varying the wording of the rationales more than their semantic content. GPT-$4$o, by contrast, exhibited temperature-sensitive reductions in lexical and structural grounding alongside its consistency losses.

Taken together, annotation reliability, explanation consistency and grounding, and annotator preference characterize complementary, yet distinct internal properties of LLM-generated annotations and their accompanying explanations. Reliability and explanation consistency capture the stability of labels and rationales across repeated responses, a criterion that a system emitting invariant outputs could equally satisfy. Explanation grounding instead measures how closely each rationale relates to its underlying utterance, task framing, and predicted labels, while the preference study measures relative preference between system outputs. As such, while these measures cannot establish correctness in the absence of a ground truth, reporting them jointly provides a more complete account of LLM behavior during annotation than label-level reliability alone.

\section{Limitations and Future Work}
\label{sec:limitations}

It is important to situate these contributions within their demonstrated scope. While the analyses presented here report annotation reliability, explanation grounding and relevance, and annotator preference across configurations, they do not constitute a claim of objective correctness against an external gold standard. As \citet{kaikaus2} showed, even annotators filtered to graduate-level domain expertise exhibit substantial disagreement when annotating emotional content in financial discourse, reflecting the inherent subjectivity of the task. 
Consequently, no unique gold label exists. Independent human references nonetheless retain value, as they can preserve the range of reasonable interpretations rather than impose a single correct answer, and the absence of such a reference is a limitation of the present study.
Within this framing, the results reported here indicate that carefully configured LLM annotation systems can produce annotations that are reliable across repeated responses and accompanied by data- and task-relevant explanations in settings where definitive ground truth is unavailable.
Future work may therefore construct a human-annotated subset of the corpus that preserves annotator disagreement as a point of comparison, acknowledging that such a reference would reflect expert interpretation rather than objective correctness.

A related epistemic boundary concerns the model-generated rationales central to our framework, as they may function as post-hoc verbalizations rather than faithful traces of the annotation process. As such, the explanation-based content and consistency metrics do not capture internal reasoning fidelity. Whether explanation consistency adds information beyond label agreement is examined in Section~\ref{sec:exp_results:within_configuration}. Future work may examine this relationship more directly by leveraging models that expose intermediate reasoning traces, either as a diagnostic signal in place of the explanations or as a complement to the present approach, by enabling comparison between generated reasoning traces and explanations.

A separate limitation concerns the representation of acoustic information as aggregate statistics over the full utterances, a choice consistent with established SER research \citep{latif2023large, santoso_icassp2024, wu_beyond2025}. For longer utterances, this representation discards temporal dynamics that may carry emotionally relevant information.
Moreover, because these features are provided as raw values, differences in baseline pitch and loudness across speakers, as well as differences in recording channel and gain across calls and participants, may be interpreted by the model as affective cues. 
While the features are extracted from noise-reduced audio to limit teleconference noise, and the prompt allows values to be interpreted relative to earlier turns by including features of all preceding utterances, no explicit speaker- or recording-level normalization is applied. Future work should explore utterance-level temporal binning as a more fine-grained acoustic representation, normalization of acoustic features relative to speaker and recording conditions, and raw audio input to multimodal LLMs.

Several additional research directions warrant exploration. The proposed framework should continue to be studied on a broader set of LLMs in addition to a more thorough system-level configuration analysis. Given that the framework introduced here is designed in a domain- and task-agnostic fashion, applying it to settings outside affective computing in financial discourse would determine the scope of its applicability. Additionally, exploring interactive or human-in-the-loop pipelines in which explanation-based diagnostics are used not only to assess but also to iteratively refine LLM-generated annotations represents a natural extension of the present approach.
Future preference studies could likewise randomize the order in which candidate label sets are presented, which was fixed in the present study, to rule out any influence of option position.
Finally, evaluating the annotations through downstream SER task performance offers a complementary criterion, one that requires its own reference labels for the downstream task, and warrants systematic investigation alongside the reliability and preference measures reported here.

\section{Conclusion}
\label{sec:conclusion}

This work evaluated GPT-$4$o as an annotator of emotion in earnings call Q\&A across ten prompt-temperature configurations, measuring the reliability of its labels across repeated responses, the consistency and grounding of its explanations, and the crowdsourced relative preference between system outputs. Annotations were highly reliable at low temperature, and explanations were more similar to their utterances, task instructions, and labels than to unrelated financial text in every configuration. At the system level, explanation consistency co-varied with annotation reliability, largely through a shared dependence on temperature. The same directional patterns held for Llama $3.3$ and Claude Sonnet $4.6$ within the tested configurations. 
At the utterance level, where the prompt and temperature were held fixed for each model, explanation consistency showed a weak but consistent positive association with label agreement, which persisted after controlling for utterance, explanation, and label characteristics.
Explanation consistency can therefore serve as a limited internal diagnostic of output stability. Unlike prior work on the consistency of sampled outputs, this study examines the consistency and grounding of explanations accompanying individual multi-label annotation sets in a subjective task without a unique gold label.
While none of these measures establishes correctness, future work may compare the resulting annotations against independent human references that preserve annotator disagreement.

\section*{Data Availability}

The earnings call data are licensed from S\&P Global and cannot be shared. 

\section*{Use of Generative AI}

During the preparation of this work, the authors used Claude (Anthropic) to check grammar, spelling, and redundancy, to review the manuscript for unclear or conflicting statements, and to suggest and revise wording. The authors reviewed and edited the content as needed and take full responsibility for the content of this paper.

%% The Appendices part is started with the command \appendix;
%% appendix sections are then done as normal sections
\appendix
\section{Annotation Agreement and Reliability}
\label{appendix:agreement}

This appendix complements the overall-intensity analysis in Section~\ref{sec:exp_results:agreement_reliability} by examining intra-system annotation behavior at two additional levels of granularity. At the \textit{overall-emotion} level, we compare the sets of emotions selected for each utterance, ignoring intensity. At the \textit{per-emotion} level, we analyze the intensity assigned to each emotion category independently. Together, these additional results provide a more fine-grained view of annotation agreement and IRR.

\subsection{Overall-Emotion Agreement and Reliability}

We employ Measuring Agreement on Set-Valued Items~(MASI) similarity~\citep{passonneau-2006-measuring}, which is particularly well-suited for multi-label annotations, as it explicitly measures the degree of overlap between label sets. More formally, given two annotation sets $A$ and $B$, MASI similarity is defined as:
\begin{align*}
    &\text{MASI}(A,B) = m \cdot \frac{| A \cap B|}{|A \cup B|}\text{,} \\
    \text{where } m &= 
    \begin{cases}
        1, & \text{if } A = B  \\
        \frac{2}{3}, & \text{if } A \subset B \text{ or } B \subset A \\
        \frac{1}{3}, & \text{if } A \cap B \neq \emptyset,\, A \not\subset B,\, B \not\subset A \\
        0, & \text{if } A \cap B = \emptyset  \\
    \end{cases}.
\end{align*}
Here, the ratio $\frac{|A \cap B|}{|A \cup B|}$ captures the fraction of shared labels relative to the combined size of the two sets, while the modifier $m$ adjusts for partial versus full agreement.

In practice, we use \texttt{NLTK}'s implementation~\citep{bird2009natural}, which computes MASI as a distance $d_{\text{MASI}}(A,B) = 1 - \text{MASI}(A,B)$ bounded in $[0, 1]$. For each annotation system, we compute the MASI distance between each pair of the three responses for every utterance, treating a response that assigns no emotion as the set $\{$\textit{Neutral}$\}$. To enhance interpretability, each response pair is then categorized into one of three classes, namely, full agreement ($d_{\text{MASI}} = 0$), partial agreement ($0 < d_{\text{MASI}} < 1$), and full disagreement ($d_{\text{MASI}} = 1$), with percentages computed over all response pairs. Moreover, to evaluate reliability for overall-emotion, we leverage \texttt{NLTK}'s implementation of $\alpha$, instantiated with $d_{\text{MASI}}(A,B)$ as the disagreement function.

\begin{table*}[!t]
\caption{Agreement level (\%) and Krippendorff's Alpha ($\alpha$) scores for overall-emotion within each annotation system.}
\label{tab:irr_agreement_overall:prompt_temp}
\centering
\renewcommand{\arraystretch}{1.2}
\setlength{\tabcolsep}{4pt}
\begin{tabular}{cc cccc}
\toprule
\multicolumn{2}{c}{\textbf{Annotation System}} 
  & \multicolumn{4}{c}{\textbf{Overall-Emotion}} \\
\cmidrule(lr){1-2}\cmidrule(lr){3-6}
\textit{Prompt} & \texttt{temperature} 
  & \textit{Agreement} & \textit{Partial} 
  & \textit{Disagreement} & \textit{Alpha ($\alpha$)} \\
\midrule
\multirow{5}{*}{Two-Stage}   
  & 0         & \textbf{87.23} & 12.59 & 0.18          & \textbf{0.88} \\
  & $10^{-6}$ & \textbf{86.45} & 13.44 & 0.11          & \textbf{0.88} \\
  & 0.1       & 84.98          & 14.98 & \textbf{0.04} & \textbf{0.87} \\
  & 0.5       & 67.05          & 32.65 & 0.29          & 0.70 \\
  & 1.0       & 48.68          & 50.68 & 0.63          & 0.53 \\[4pt]
\cdashline{1-6}
\noalign{\vspace{4pt}}
\multirow{5}{*}{\shortstack{Two-Stage\\Audio}} 
  & 0         & \textbf{86.02} & 13.85 & 0.13          & \textbf{0.87} \\
  & $10^{-6}$ & \textbf{86.44} & 13.43 & 0.13          & \textbf{0.88} \\
  & 0.1       & 83.50          & 16.43 & \textbf{0.06} & \textbf{0.85} \\
  & 0.5       & 64.97          & 34.68 & 0.35          & 0.68 \\
  & 1.0       & 46.24          & 53.14 & 0.62          & 0.50 \\
\bottomrule
\end{tabular}
\end{table*}

% \begin{landscape}
\begin{table*}[!t]
\caption{Per-emotion Krippendorff's Alpha ($\alpha$) scores (first row) and label frequencies as percentages (second row) across annotation systems, designated by prompt type and \texttt{temperature} values.}
\label{tab:irr_emotion_intensities:prompt_temp}
\centering
\renewcommand{\arraystretch}{1.05}
\setlength{\tabcolsep}{6pt}
\newcolumntype{C}[1]{>{\centering\arraybackslash}p{#1}}
\newcolumntype{L}[1]{>{\raggedright\arraybackslash}p{#1}}
\begin{tabular}{cr ccccc ccccc}
\toprule
& & \multicolumn{5}{c}{\textbf{Two-Stage}} 
    & \multicolumn{5}{c}{\textbf{Two-Stage Audio}} \\
\cmidrule(lr){3-7}\cmidrule(lr){8-12}
\textbf{Emotion} &
  & $\mathit{0}$ & $\mathit{10^{-6}}$ & $\mathit{0.1}$ & $\mathit{0.5}$ & $\mathit{1.0}$
  & $\mathit{0}$ & $\mathit{10^{-6}}$ & $\mathit{0.1}$ & $\mathit{0.5}$ & $\mathit{1.0}$ \\
\midrule
\multirow{2}{*}{\shortstack[c]{Anger/\\Annoyance}}
  & Alpha ($\alpha$) & $0.92$ & $0.90$ & $0.90$ & $0.74$ & $0.60$ & $0.91$ & $0.92$ & $0.90$ & $0.74$ & $0.59$ \\
  & Freq. (\%)     & $2.0$  & $2.0$  & $2.0$  & $2.1$  & $2.3$  & $2.6$  & $2.7$  & $2.7$  & $2.8$  & $3.1$  \\[2pt]
\cdashline{1-12}\noalign{\vspace{2pt}}
\multirow{2}{*}{\shortstack[c]{Anticipation/\\Interest}}
  & Alpha ($\alpha$) & $0.95$ & $0.94$ & $0.95$ & $0.85$ & $0.72$ & $0.94$ & $0.94$ & $0.94$ & $0.84$ & $0.71$ \\
  & Freq. (\%)     & $29.6$ & $29.6$ & $29.5$ & $29.3$ & $29.0$ & $30.6$ & $30.5$ & $30.4$ & $30.2$ & $29.7$ \\[2pt]
\cdashline{1-12}\noalign{\vspace{2pt}}
\multirow{2}{*}{Disgust}
  & Alpha ($\alpha$) & $0.92$ & $0.90$ & $0.91$ & $0.73$ & $0.56$ & $0.93$ & $0.88$ & $0.89$ & $0.67$ & $0.52$ \\
  & Freq. (\%)     & $0.2$  & $0.2$  & $0.2$  & $0.2$  & $0.3$  & $0.2$  & $0.1$  & $0.2$  & $0.2$  & $0.3$  \\[2pt]
\cdashline{1-12}\noalign{\vspace{2pt}}
\multirow{2}{*}{\shortstack[c]{Fear/\\Apprehension}}
  & Alpha ($\alpha$) & $0.93$ & $0.93$ & $0.93$ & $0.83$ & $0.73$ & $0.92$ & $0.92$ & $0.91$ & $0.82$ & $0.71$ \\
  & Freq. (\%)     & $15.5$ & $15.6$ & $15.6$ & $15.5$ & $15.3$ & $14.3$ & $14.4$ & $14.4$ & $14.3$ & $14.3$ \\[2pt]
\cdashline{1-12}\noalign{\vspace{2pt}}
\multirow{2}{*}{Happy/Joy}
  & Alpha ($\alpha$) & $0.95$ & $0.95$ & $0.95$ & $0.88$ & $0.78$ & $0.95$ & $0.95$ & $0.94$ & $0.86$ & $0.76$ \\
  & Freq. (\%)     & $11.0$ & $10.9$ & $11.0$ & $11.0$ & $10.9$ & $11.4$ & $11.4$ & $11.4$ & $11.3$ & $11.2$ \\[2pt]
\cdashline{1-12}\noalign{\vspace{2pt}}
\multirow{2}{*}{Sad}
  & Alpha ($\alpha$) & $0.90$ & $0.90$ & $0.90$ & $0.78$ & $0.64$ & $0.90$ & $0.90$ & $0.88$ & $0.76$ & $0.61$ \\
  & Freq. (\%)     & $2.5$  & $2.5$  & $2.5$  & $2.6$  & $2.8$  & $2.8$  & $2.9$  & $2.9$  & $2.9$  & $3.3$  \\[2pt]
\cdashline{1-12}\noalign{\vspace{2pt}}
\multirow{2}{*}{Surprise}
  & Alpha ($\alpha$) & $0.88$ & $0.86$ & $0.85$ & $0.68$ & $0.50$ & $0.85$ & $0.87$ & $0.84$ & $0.65$ & $0.45$ \\
  & Freq. (\%)     & $8.7$  & $8.7$  & $8.8$  & $9.1$  & $9.9$  & $7.1$  & $7.2$  & $7.2$  & $7.8$  & $8.5$  \\[2pt]
\cdashline{1-12}\noalign{\vspace{2pt}}
\multirow{2}{*}{\shortstack[c]{Trust/\\Acceptance}}
  & Alpha ($\alpha$) & $0.95$ & $0.95$ & $0.95$ & $0.86$ & $0.75$ & $0.96$ & $0.95$ & $0.94$ & $0.87$ & $0.74$ \\
  & Freq. (\%)     & $30.5$ & $30.4$ & $30.4$ & $30.1$ & $29.5$ & $31.0$ & $30.8$ & $30.8$ & $30.5$ & $29.8$ \\
\bottomrule
\end{tabular}
\end{table*}
% \end{landscape}

Table~\ref{tab:irr_agreement_overall:prompt_temp} summarizes MASI-based agreement and $\alpha$ for each annotation system in predicting overall-emotion. A general trend can be observed where both agreement and reliability decreased as the temperature increased, reflecting the expected trade-off between determinism and variability. Interestingly, the percentage of disagreement only increased minimally, whereas partial agreement experienced non-linear growth as the LLM became less deterministic, 
indicating that  more ``creative'' configurations tend to produce small but frequent deviations rather than completely divergent label sets. 
While a similar trend can be seen with respect to the Two-Stage Audio Prompt, it generally exhibited slightly lower agreement and $\alpha$ compared to its respective text-only counterparts, likely due to the additional variability introduced by the audio information. Examining reliability more closely, we see that the three smallest \texttt{temperature} settings (i.e., $0$, $10^{-6}$, and $0.1$) achieved high reliability regardless of prompt variation.

\subsection{Per-Emotion Ordinal Reliability}

To examine annotation behavior at the per-emotion level, we analyze IRR using the ordinal variant of $\alpha$, with the resulting scores reported in Table~\ref{tab:irr_emotion_intensities:prompt_temp}. Our results showed that the most deterministic annotation systems were consistently reliable irrespective of the specific emotion. However, $\alpha$ degraded in a non-uniform manner as temperature increased. Indeed, while annotations obtained from the $0.5$ setting achieved moderate-to-sufficient $\alpha$ for several emotions, those from the $1.0$ setting were shown to be largely unreliable.
Moreover, we found that the most frequently occurring emotions, i.e., \textit{anticipation/interest}, \textit{fear/apprehension}, \textit{happy/joy}, and \textit{trust/acceptance}, exhibited the highest reliability, achieving $\alpha>0.80$ on four of the five temperature settings in both the Two-Stage and Two-Stage Audio Prompt configurations.

%%%%%%%%%%%%%%%%%%%%%%%%%%%%%%%%%%%%%%%%%%%%%%%%%%%%%%%%%%%%%%%%%%%%%%%%%%%%%%%%%%%%%%%%%%%%%%%%%%%%%%%%%%%%%%%%%%%%%%%%%%%%%%%%%%%%%%%%%%%%

\section{Explanation Grounding and Relevance}
\label{appendix:exp_quality}

This appendix provides supplementary material for the analysis of the grounding of LLM-generated explanations detailed in Section~\ref{sec:exp_results:explanation_quality}. 
We first quantify the length disparity between prompts, task instructions, and LLM-generated explanations, and then summarize the hallucination cases observed at the highest \texttt{temperature} setting.

\begin{table}[!t]
\caption{Descriptive statistics, including mean ($\mu$) and 
standard deviation ($\sigma$), of the number of sentences 
and tokens in the overall prompt, task instructions, and 
GPT-$4$o-generated explanations.}
\label{tab:prompt_vs_explanation_stats}
\setlength{\tabcolsep}{4pt}
\centering
\renewcommand{\arraystretch}{1.2}
\newcolumntype{L}[1]{>{\raggedright\arraybackslash}p{#1}}
\newcolumntype{C}[1]{>{\centering\arraybackslash}p{#1}}
\begin{tabular}{lccc}%{L{4.05cm} C{3.05cm} C{2.625cm} C{2.75cm}}
\toprule
\multicolumn{1}{c}{\multirow{2}{*}{\textbf{Attribute (Stat)}}}
  & \multirow{2}{*}{\textbf{Prompts}} 
  & \multirow{2}{*}{\shortstack{\textbf{Task}\\\textbf{Instructions}}} 
  & \multirow{2}{*}{\textbf{Explanations}} \\
  & & & \\
\midrule
\# of Sentences (min)              & $7$                      & $4$                    & $1$                \\
\# of Sentences (max)              & $275$                    & $61$                   & $20$               \\
\# of Sentences ($\mu \pm \sigma$) & $103.55 \pm 54.14$       & $10.34 \pm 5.20$       & $4.66 \pm 1.16$    \\[4pt]
\cdashline{1-4}
\noalign{\vspace{4pt}}
\# of Tokens (min)                 & $644$                    & $167$                  & $27$               \\
\# of Tokens (max)                 & $14525$                  & $1642$                 & $315$              \\
\# of Tokens ($\mu \pm \sigma$)    & $4433.16 \pm 2499.53$    & $375.73 \pm 131.62$    & $119.18 \pm 32.23$ \\
\bottomrule
\end{tabular}
\end{table}

\subsection{Length Disparity of Prompts vs. Explanations}
\label{appendix:exp_quality:length}

Table~\ref{tab:prompt_vs_explanation_stats} reports descriptive statistics on the number of sentences and tokens in the full prompts, the task-instruction segment, and the GPT-$4$o-generated explanations. Prompts are, on average, more than an order of magnitude longer than explanations, with task instructions occupying an intermediate range. This pronounced length disparity motivates our decision to compare explanations against more focused prompt-derived components rather than the entire prompt.

\subsection{Analysis of Hallucinations}
\label{appendix:exp_quality:hallucinations}

During the course of our analysis, we also identified several cases of hallucination in the explanation outputs. While the vast majority of explanations conformed to the expected structure and content boundaries, there were nine instances, each generated under a \texttt{temperature} setting of $1.0$, that exhibited uncontrolled and nonsensical behavior. Specifically, GPT-$4$o first produced a syntactically valid explanation that was delimited by the closing JSON symbol, but then continued generating unbounded text that was unrelated to the task. Manual inspection confirmed that the explanations themselves were coherent and relevant up to the delimiter, suggesting that the subsequent hallucinations were due to failures in output control rather than breakdowns in internal annotation logic.

% \begin{landscape}
\begin{table*}[!t]
\caption{Summary of the nine hallucination cases observed in GPT-$4$o-generated explanations, all occurring at a \texttt{temperature} setting of $1.0$. Hallucination length is reported in tokens.}
\label{tab:hallucinations}
\setlength{\tabcolsep}{4pt}
\centering
\renewcommand{\arraystretch}{1.3}
\newcolumntype{L}[1]{>{\raggedright\arraybackslash}p{#1}}
\newcolumntype{C}[1]{>{\centering\arraybackslash}p{#1}}
\begin{tabular}{C{2.5cm} C{3.4cm} C{1.3cm} C{8.1cm}}% \begin{tabular}{C{2.8cm} C{4.45cm} C{1.3cm} C{9.5cm}}
\toprule
\multirow{2.5}{*}{\textbf{Earnings Call}} 
  & \textbf{Annotation System} 
  & \multicolumn{2}{c}{\textbf{Hallucination}} \\
\cmidrule(lr){2-2}\cmidrule(lr){3-4} 
  & \textit{Prompt} \& \texttt{temperature} 
  & \textit{Length} 
  & \textit{Excerpt} \\
\midrule
NKE Q1 2014  & \small{Two-Stage} \& $1.0$       & $2927$ & \adjustbox{valign=m, margin=0pt 2pt}{\includegraphics[width=\linewidth]{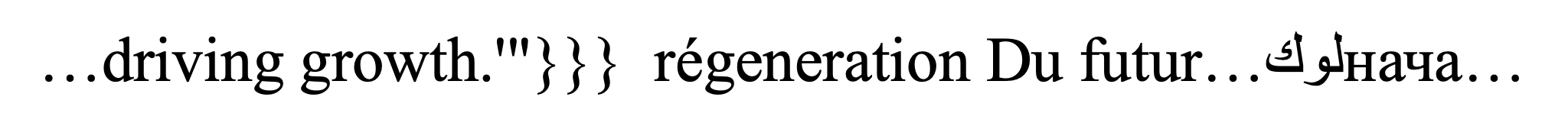}} \\
\cdashline{1-4}
CSCO Q4 2020 & \small{Two-Stage Audio} \& $1.0$  & $365$  & \adjustbox{valign=m, margin=0pt 2pt}{\includegraphics[width=\linewidth]{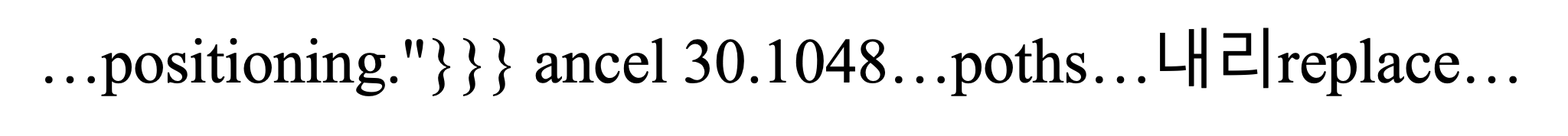}} \\
\cdashline{1-4}
NKE Q3 2020  & \small{Two-Stage Audio} \& $1.0$  & $349$  & \adjustbox{valign=m, margin=0pt 2pt}{\includegraphics[width=\linewidth]{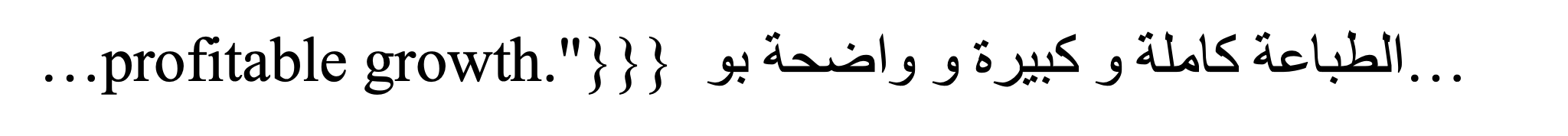}} \\
\cdashline{1-4}
NUE Q2 2021  & \small{Two-Stage} \& $1.0$        & $28$   & \adjustbox{valign=m, margin=0pt 2pt}{\includegraphics[width=\linewidth]{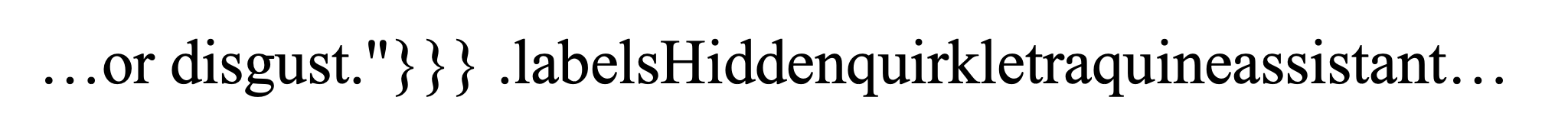}} \\
\cdashline{1-4}
GPC Q1 2011  & \small{Two-Stage} \& $1.0$        & $23$   & \adjustbox{valign=m, margin=0pt 2pt}{\includegraphics[width=\linewidth]{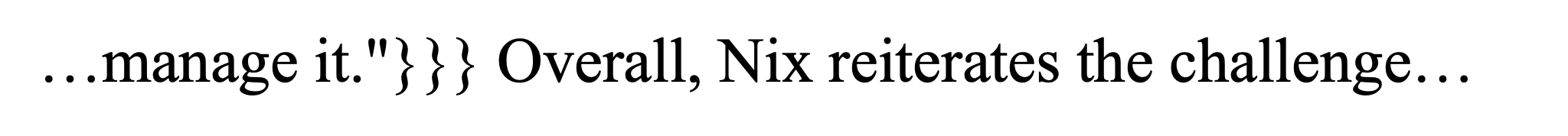}} \\
\cdashline{1-4}
BA Q2 2020   & \small{Two-Stage Audio} \& $1.0$  & $19$   & \adjustbox{valign=m, margin=0pt 2pt}{\includegraphics[width=\linewidth]{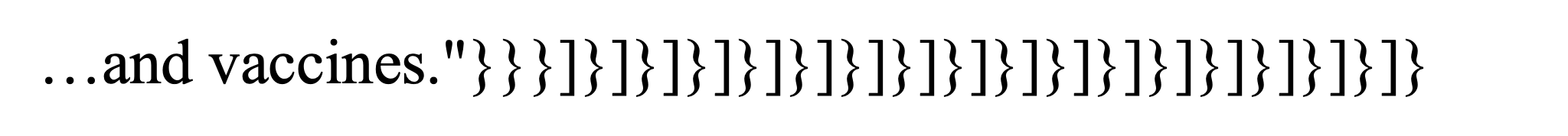}} \\
\cdashline{1-4}
MSFT Q3 2020 & \small{Two-Stage Audio} \& $1.0$  & $11$   & \adjustbox{valign=m, margin=0pt 2pt}{\includegraphics[width=\linewidth]{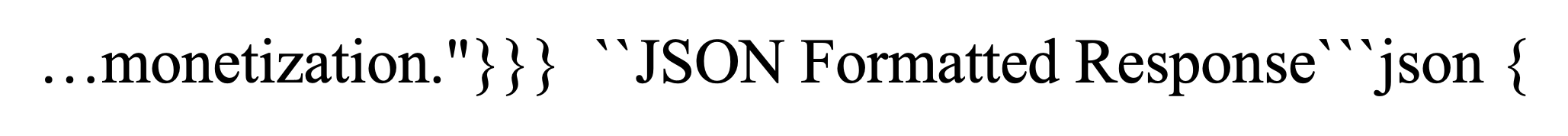}} \\
\cdashline{1-4}
TRV Q1 2020  & \small{Two-Stage Audio} \& $1.0$  & $2$    & \adjustbox{valign=m, margin=0pt 2pt}{\includegraphics[width=\linewidth]{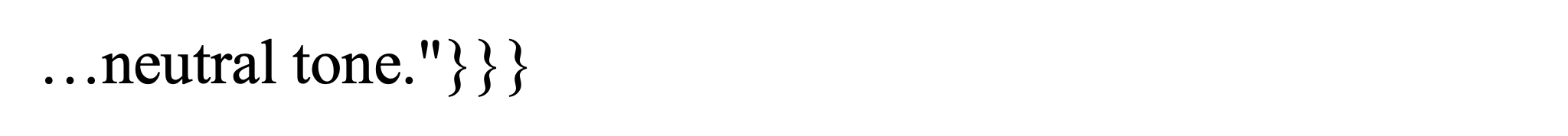}} \\
\cdashline{1-4}
CSCO Q4 2015 & \small{Two-Stage Audio} \& $1.0$  & $2$    & \adjustbox{valign=m, margin=0pt 2pt}{\includegraphics[width=\linewidth]{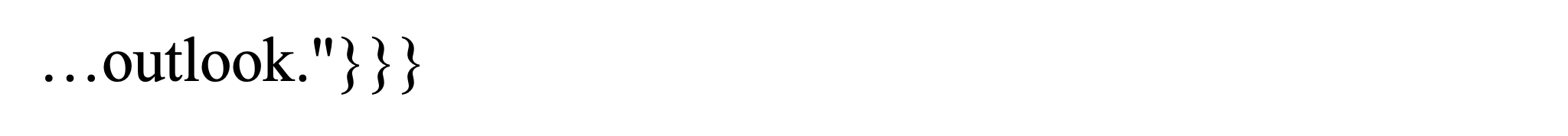}} \\
\bottomrule
\end{tabular}
\end{table*}
% \end{landscape}

These cases, summarized in Table~\ref{tab:hallucinations}, were retained in the dataset for transparency, but the hallucinated portions were excluded from our prior analyses to prevent distortion in the embedding comparisons. Nevertheless, the presence of such failures underscores the importance of caution when using LLMs for structured annotation tasks.

%%%%%%%%%%%%%%%%%%%%%%%%%%%%%%%%%%%%%%%%%%%%%%%%%%%%%%%%%%%%%%%%%%%%%%%%%%%%%%%%%%%%%%%%%%%%%%%%%%%%%%%%%%%%%%%%%%%%%%%%%%%%%%%%%%%%%%%%%%%%

\section{Crowdsourced Preference Study}
\label{appendix:crowdsourced_survey}

This appendix provides supplementary material for the crowdsourced preference study in Section~\ref{sec:exp_results:crowdsourced_quality}. We first describe the survey design and the submission quality-control criteria, followed by additional analyses of participant preference and IRR. Lastly, we examine the cases in which participants found neither candidate label set satisfactory and provided their own annotations, comparing these annotations against the label sets they were given.

\begin{figure}[!t]
\centering
\includegraphics[width=.83\linewidth]{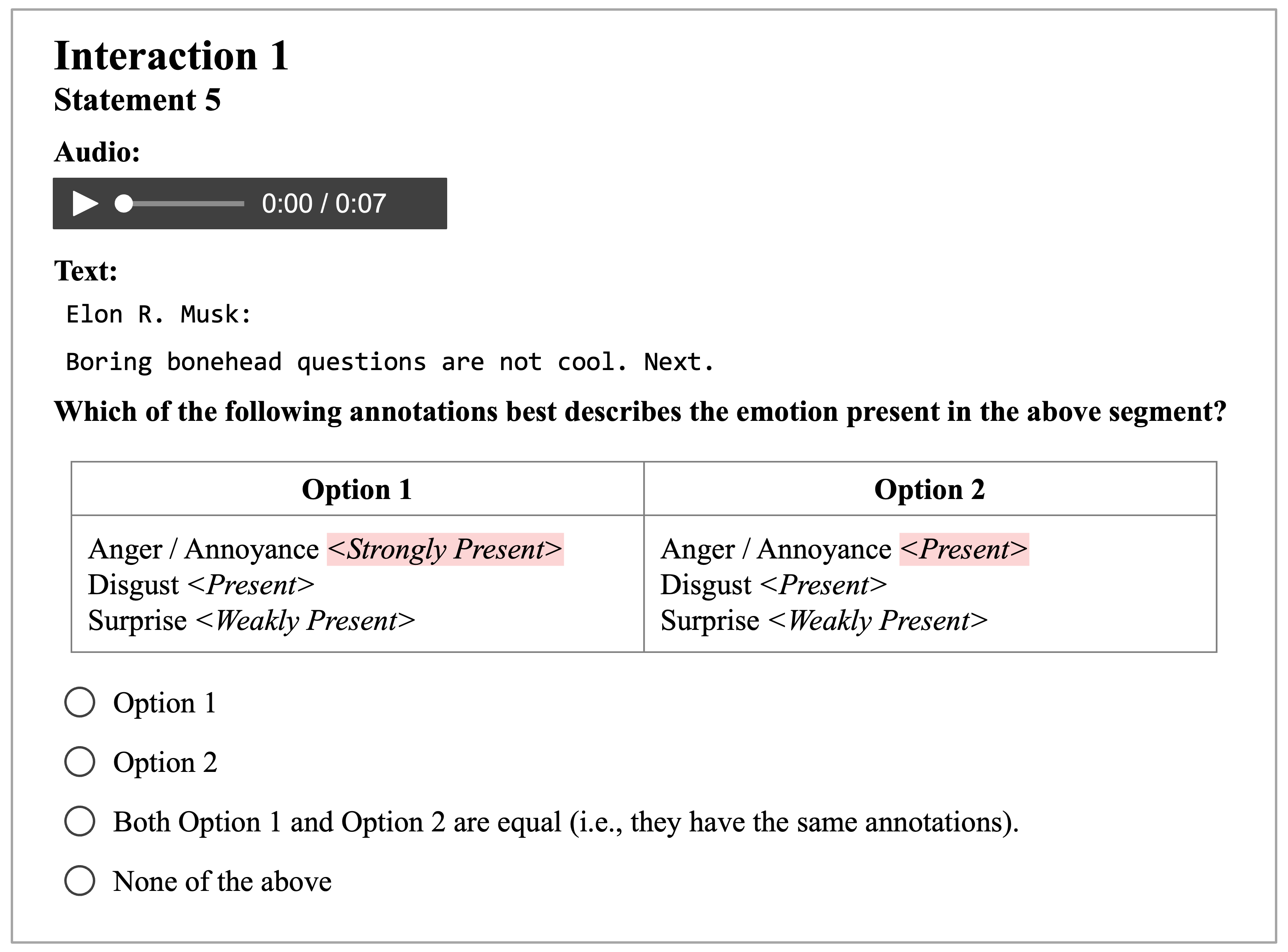}
  \caption{\textbf{Example survey block from the crowdsourced preference study.} Participants were presented with the audio and transcript of an individual utterance, along with two candidate annotation sets, and asked to select the option they deemed most accurate.}
  \label{fig:qualtrics_quality}
\end{figure}

\subsection{Survey Design and Submission Quality Control}
\label{appendix:crowdsourced_survey:design}

Each survey comprised multiple blocks corresponding to specific utterances from an earnings call. In each block, the audio recording and transcript of an utterance were shown alongside the two candidate annotation sets. As depicted in Figure~\ref{fig:qualtrics_quality}, annotations were displayed in a structured table format such that individual emotions were listed together with their corresponding intensity ratings. In both comparisons, the label set of System A was presented as the first option.

\begin{table}[!t]
\caption{Number of emotions whose intensity differed between the two candidate label sets, for the $545$ and $602$ utterances with distinct label sets in Comparisons 1 and 2, respectively. Where a single emotion differed, the difference was one intensity level in every case.}
\label{tab:label_set_differences}
\centering
\renewcommand{\arraystretch}{1.2}
\setlength{\tabcolsep}{10pt}
\begin{tabular}{c cc}
\toprule
\makecell{\textbf{\# of Differing}\\\textbf{Emotions}} & \textbf{Comparison 1} & \textbf{Comparison 2} \\
\midrule
$1$          & $353$ ($64.77\%$) & $421$ ($69.93\%$) \\
$2$          & $146$ ($26.79\%$) & $148$ ($24.58\%$) \\
$3$          & $37$ ($6.79\%$)   & $27$ ($4.49\%$)   \\
$4$ or more  & $9$ ($1.65\%$)    & $6$ ($1.00\%$)    \\
\bottomrule
\end{tabular}
\end{table}

One notable issue is that label sets often differed subtly (e.g., a variation in the intensity of a single emotion), necessitating careful attention from participants. As shown in Table~\ref{tab:label_set_differences}, the two label sets most often differed in a single emotion, and in all such utterances the two intensities were exactly one level apart. Thus, to monitor data quality, we identified utterances for which two distinct annotation systems happened to produce identical label sets and included these pairs as attention-check blocks. The option to indicate that the two label sets were identical was provided in every block, including those with distinct label sets.

Participants failed an attention check when they incorrectly selected either label set as the most accurate, instead of indicating that the two were identical, or left the block unanswered. Indicating that two distinct label sets were identical was similarly counted as a failure. A submission was excluded when its failures exceeded $20\%$ of the attention checks in its survey or when it was completed in less time than the duration of the call's audio. Under these criteria, $191$ of $320$ submissions were retained in Comparison 1 and $207$ of $452$ in Comparison 2, which, given that participants could complete multiple surveys, corresponded to $187$ and $155$ unique participants, as reported in Table~\ref{tab:quality_crowdsourced}.

\subsection{Additional Statistical and IRR Analyses}
\label{appendix:crowdsourced_survey:analysis}

\begin{table}[!t]
\caption{Preference analysis on the utterances with distinct label sets. The exact binomial test and the mixed-effects estimate use the responses that selected one of the two systems, and both refer to the probability that System A is selected, where $0.5$ indicates no preference. Participant IRR is the nominal variant of Krippendorff's Alpha~($\alpha$) computed over all four response options.}
\label{tab:preference_analysis}
\centering
\renewcommand{\arraystretch}{1.2}
\setlength{\tabcolsep}{5pt}
\begin{tabular}{@{}ll cc@{}}
\toprule
\multicolumn{2}{c}{\textbf{Analysis}} & \textbf{Comparison 1} & \textbf{Comparison 2} \\
\midrule
\multirow{5}{*}{\shortstack[l]{\textbf{Exact Binomial}\\\textbf{Test}}}
  & \# of Responses            & $1{,}910$          & $2{,}351$          \\
  & System A Selected          & $937$              & $1{,}247$          \\
  & System A Share             & $0.491$            & $0.530$            \\
  & $95\%$ CI                  & $[0.468, 0.513]$   & $[0.510, 0.551]$   \\
  & $p$-value                  & $0.423$            & $0.003$            \\
\noalign{\vspace{4pt}}
\cdashline{1-4}
\noalign{\vspace{4pt}}
\multirow{2}{*}{\shortstack[l]{\textbf{Mixed-Effects}\\\textbf{Model}}}
  & Estimate                   & $0.490$            & $0.531$            \\
  & $95\%$ CI                  & $[0.463, 0.518]$   & $[0.508, 0.555]$   \\
\noalign{\vspace{4pt}}
\cdashline{1-4}
\noalign{\vspace{4pt}}
\multirow{2}{*}{\shortstack[l]{\textbf{Participant}\\\textbf{IRR}}}
  & Nominal $\alpha$                   & $0.094$            & $0.062$            \\
  & $95\%$ CI                  & $[0.060, 0.131]$   & $[0.034, 0.091]$   \\
\bottomrule
\end{tabular}
\end{table}

Relative preference was assessed on the utterances with distinct label sets, using responses that selected one of the two systems. Because each utterance received responses from several participants and each participant responded to multiple utterances, individual responses are not independent. To account for this, the mixed-effects logistic regression described in Section~\ref{sec:exp_results:crowdsourced_quality} was fit separately for each comparison, with the outcome indicating whether System A was selected. The mixed-effects estimate is the fitted intercept expressed as a probability, with a $95\%$ confidence interval. In both comparisons, participants did not differ detectably in their overall tendency to select System A, as the variance of the participant random intercept was estimated to be approximately zero. Table~\ref{tab:preference_analysis} also reports the share of these responses that selected System A, together with an exact binomial test of whether this share differs from $0.5$, which treats all responses as independent. The IRR among participants was computed over all four response options, with confidence intervals obtained from $2{,}000$ bootstrap resamples of utterances.

\subsection{Participant vs. GPT-4o Annotations}
\label{appendix:crowdsourced_survey:annotations}

\begin{table}[!t]
\caption{Mean and standard deviation ($\mu\pm\sigma$) of the ordinal distance between the annotations provided by participants and the candidate label sets they replaced, for the responses that selected ``None of the above". For utterances with identical label sets, a single distance is reported, as both systems produced the same label set.}
\label{tab:participant_annotations}
\centering
\renewcommand{\arraystretch}{1.2}
\setlength{\tabcolsep}{6pt}
\begin{tabular}{@{}ll cc@{}}
\toprule
\multicolumn{2}{c}{\textbf{Label Sets}} & \textbf{Comparison 1} & \textbf{Comparison 2} \\
\midrule
\multirow{3}{*}{\textbf{Distinct}}
  & \# of Responses            & $140$             & $129$             \\
  & Distance from System A     & $0.32 \pm 0.14$   & $0.28 \pm 0.12$   \\
  & Distance from System B     & $0.30 \pm 0.14$   & $0.29 \pm 0.12$   \\
\noalign{\vspace{4pt}}
\cdashline{1-4}
\noalign{\vspace{4pt}}
\multirow{2}{*}{\textbf{Identical}}
  & \# of Responses            & $228$             & $257$             \\
  & Distance from Shared Set   & $0.27 \pm 0.13$   & $0.25 \pm 0.11$   \\
\bottomrule
\end{tabular}
\end{table}

For each response in which a participant selected ``None of the above", reported as ``Neither" in Table~\ref{tab:quality_crowdsourced}, they were required to provide their own annotation. We compared each of these annotations with the candidate label sets it replaced using ordinal distance, defined as $1 - \text{ORD}(A,B)$, where $\text{ORD}(\cdot)$ is the ordinal similarity function described in Section~\ref{sec:exp_results:agreement_reliability}. The resulting distances are reported in Table~\ref{tab:participant_annotations}, separately for utterances with distinct and identical label sets. As these annotations were provided after participants viewed the candidate label sets and cover only the label sets that participants rejected, this comparison is descriptive.

%%%%%%%%%%%%%%%%%%%%%%%%%%%%%%%%%%%%%%%%%%%%%%%%%%%%%%%%%%%%%%%%%%%%%%%%%%%%%%%%%%%%%%%%%%%%%%%%%%%%%%%%%%%%%%%%%%%%%%%%%%%%%%%%%%%%%%%%%%%%

\section{Multi-Model Analysis}
\label{appendix:generalizability}

This appendix provides supplementary material for the multi-model analysis reported in Section~\ref{sec:exp_results:generalizability}. 
We first detail the structural adaptations applied to the input prompts and the differences in supported \texttt{temperature} parameter ranges across models, before presenting additional results.

\subsection{Prompt Adaptation and Execution}

\begin{table*}[!t]
\caption{Prompt adaptations and execution settings for each model. For Llama $3.3$ and Claude Sonnet $4.6$, the system message contains the role assignment, call context, and task statement, the user message contains the remaining content, and the output schema is appended to the end of the user message. Prompt content was otherwise held identical across models.}
\label{tab:prompt_adaptations}
\centering
\renewcommand{\arraystretch}{1.3}
\setlength{\tabcolsep}{6pt}
\begin{adjustbox}{max width=\textwidth}
\begin{tabular}{lllccl}
\toprule
\textbf{Model} & \textbf{Delimiters} & \makecell[l]{\textbf{Message}\\\textbf{Roles}} & \makecell{\textbf{Schema}\\\textbf{Enforcement}} & \makecell{\textbf{Supported}\\\texttt{temperature}} & \makecell[l]{\textbf{Azure}\\\textbf{Endpoint}} \\
\midrule
GPT-$4$o 
  & \makecell[l]{\texttt{-{}-{}-}\,context\,\texttt{-{}-{}-}\\\texttt{\textasciigrave\textasciigrave\textasciigrave}\,statement\,\texttt{\textasciigrave\textasciigrave\textasciigrave}} 
  & System 
  & \makecell{Structured\\Outputs}
  & $[0, 2]$ 
  & \makecell[l]{OpenAI\\Chat Completions} \\[4pt]
\cdashline{1-6}
\noalign{\vspace{4pt}}
Llama $3.3$ 
  & \makecell[l]{\texttt{-{}-{}-}\,context\,\texttt{-{}-{}-}\\\texttt{\textasciigrave\textasciigrave\textasciigrave}\,statement\,\texttt{\textasciigrave\textasciigrave\textasciigrave}} 
  & System + user 
  & Prompt only 
  & $[0, 1]$ 
  & \makecell[l]{AI Foundry\\Chat Completions} \\[4pt]
\cdashline{1-6}
\noalign{\vspace{4pt}}
\makecell[l]{Claude\\Sonnet $4.6$} 
  & \makecell[l]{\texttt{<context>}\\\texttt{<statement>}} 
  & System + user 
  & Prompt only 
  & $[0, 1]$ 
  & \makecell[l]{AI Foundry\\Messages} \\
\bottomrule
\end{tabular}
\end{adjustbox}
\end{table*}

The Two-Stage and Two-Stage Audio Prompts used for Llama $3.3$ and Claude Sonnet $4.6$ retain the complete substantive content of the original prompts, including task framing, label definitions, the Chain-of-Explanation elicitation structure, and the audio-feature representation format. However, several structural modifications were required to align each prompt with its corresponding model's requirements, as summarized in Table~\ref{tab:prompt_adaptations}. For instance, transcript and injected-context delimiters were updated for prompts executed in Claude Sonnet $4.6$, substituting XML tags (e.g., \texttt{<statement>...</statement>}) for the prior conventions shown in Figures~\ref{fig:twostage_new} and \ref{fig:twostage_new_audio}. In the case of Llama $3.3$, the documentation did not specify optimal or preferred delimiter conventions in this regard, and the original formatting was retained.

Each utterance was annotated via a stateless, single-turn call, with no context persisting across API calls. In this setting, the system-and-user role distinction does not govern cross-turn instruction management. Because of this, the original GPT-$4$o prompts were sent as a single system message. The new models, however, explicitly required or recommended adopting a system-and-user role structure for chat-template-based inference, consistent with each model's deployment documentation. As such, expert role assignment and light contextual and task framing were placed in the system role, while the remaining annotation task content was placed in the user role, preserving the original ordering of prompt content established in the GPT-$4$o runs. 
Lastly, whereas GPT-$4$o allowed for native structured-response formatting enforcement, this feature was not available for either of the new models under the Azure deployments used. Instead, the output format specification was appended to the end of the user-role prompt to preserve the structured JSON schema and limit output hallucinations.

\subsection{Temperature Configuration}

The multi-model analysis examines each new model across four of the ten original system-level configurations defined during our GPT-$4$o experimentation, comprising both prompt types at each of two temperatures, $0.1$ and $1.0$. However, the numerical correspondence does not imply equivalent sampling conditions across model families. GPT-$4$o supports a \texttt{temperature} range which extends to $2.0$, meaning a value of $1.0$ occupies an intermediate position within its design space. In contrast, for Llama $3.3$ and Claude Sonnet $4.6$, this value is the highest supported under the Azure deployments used, while a \texttt{temperature} of $0.1$ is the lowest tested for these models. 
The two temperature conditions therefore carry different meanings across models. As a result, cross-model comparisons of temperature magnitude are not made, and all directional temperature claims in this study are strictly within-model.

\begin{figure*}[!t]
\centering
  \includegraphics[width=.83\linewidth]{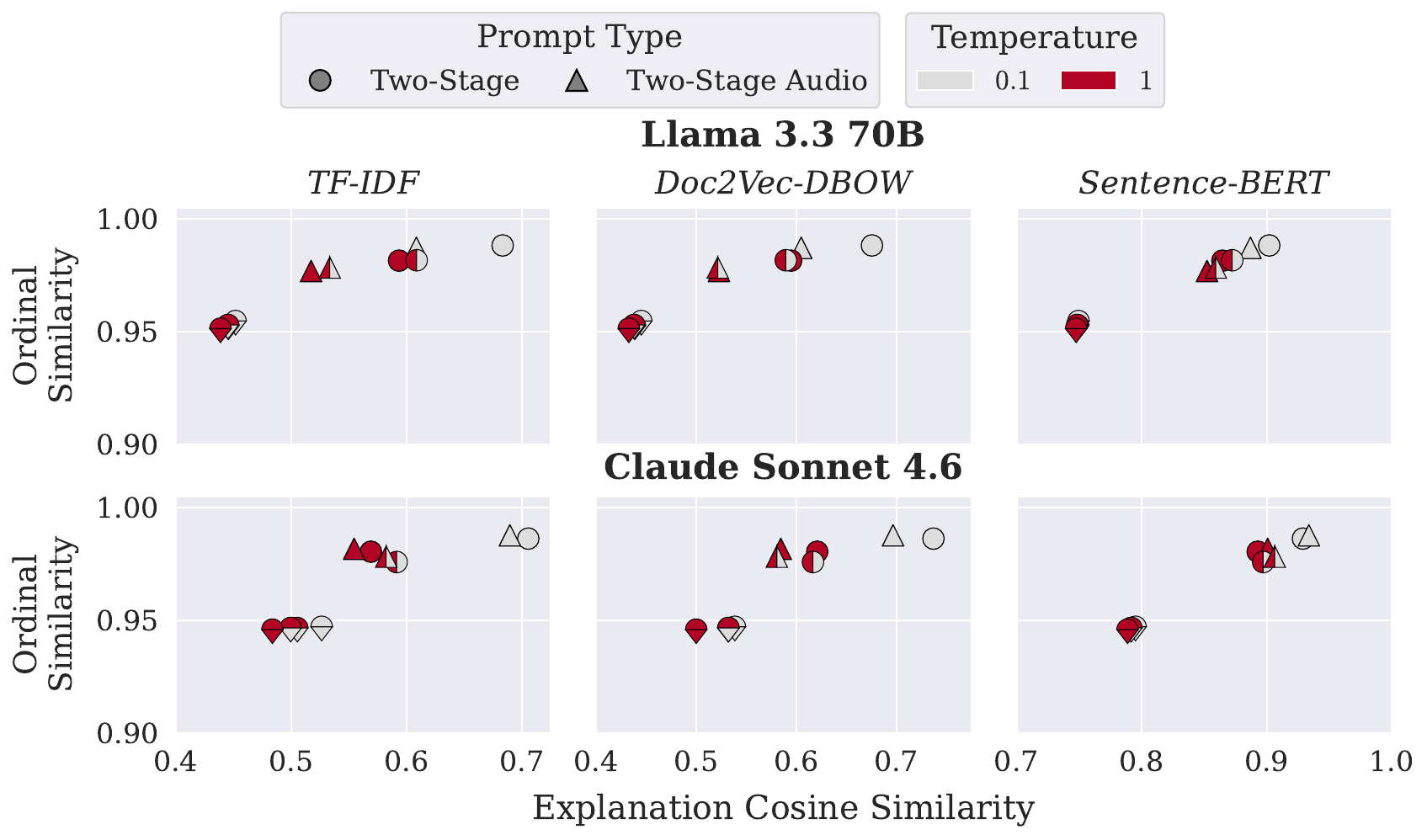}
  \caption{\textbf{Annotation agreement and explanation similarity for Llama 3.3 and Claude Sonnet 4.6.} Scatter plots of ordinal similarity against explanation cosine similarity derived from TF-IDF, Doc2Vec-DBOW, and Sentence-BERT embeddings, shown across prompt types and temperature conditions. Within each model, single markers represent intra-system comparisons, while hybrid markers combine the shape and color of each system in an inter-system pair.}
  \label{fig:extra_multi-model_correlation_analysis}
\end{figure*}

\subsection{Annotation Agreement and Explanation Similarity}
The directional relationship between explanation similarity and annotation agreement held when assessed using ordinal similarity in place of Krippendorff's Alpha, providing the observed-agreement complement to the reliability analysis reported in Section~\ref{sec:exp_results:generalizability}. As shown in Figure~\ref{fig:extra_multi-model_correlation_analysis}, configurations executed at \texttt{temperature} $0.1$ consistently achieved higher explanation similarity and higher ordinal agreement for both Llama $3.3$ and Claude Sonnet $4.6$, across both prompt types and all three embedding methods. Ordinal similarity values remained uniformly high across all configurations, consistent with its characterization as a partial-agreement measure in Section~\ref{sec:exp_results:agreement_reliability}, and the directional pattern qualitatively mirrored the previously established trends.

\subsection{Explanation Grounding and Relevance}
\label{appendix:generalizability:grounding}

\begin{figure*}[!t]
\centering
  \includegraphics[width=.83\linewidth]{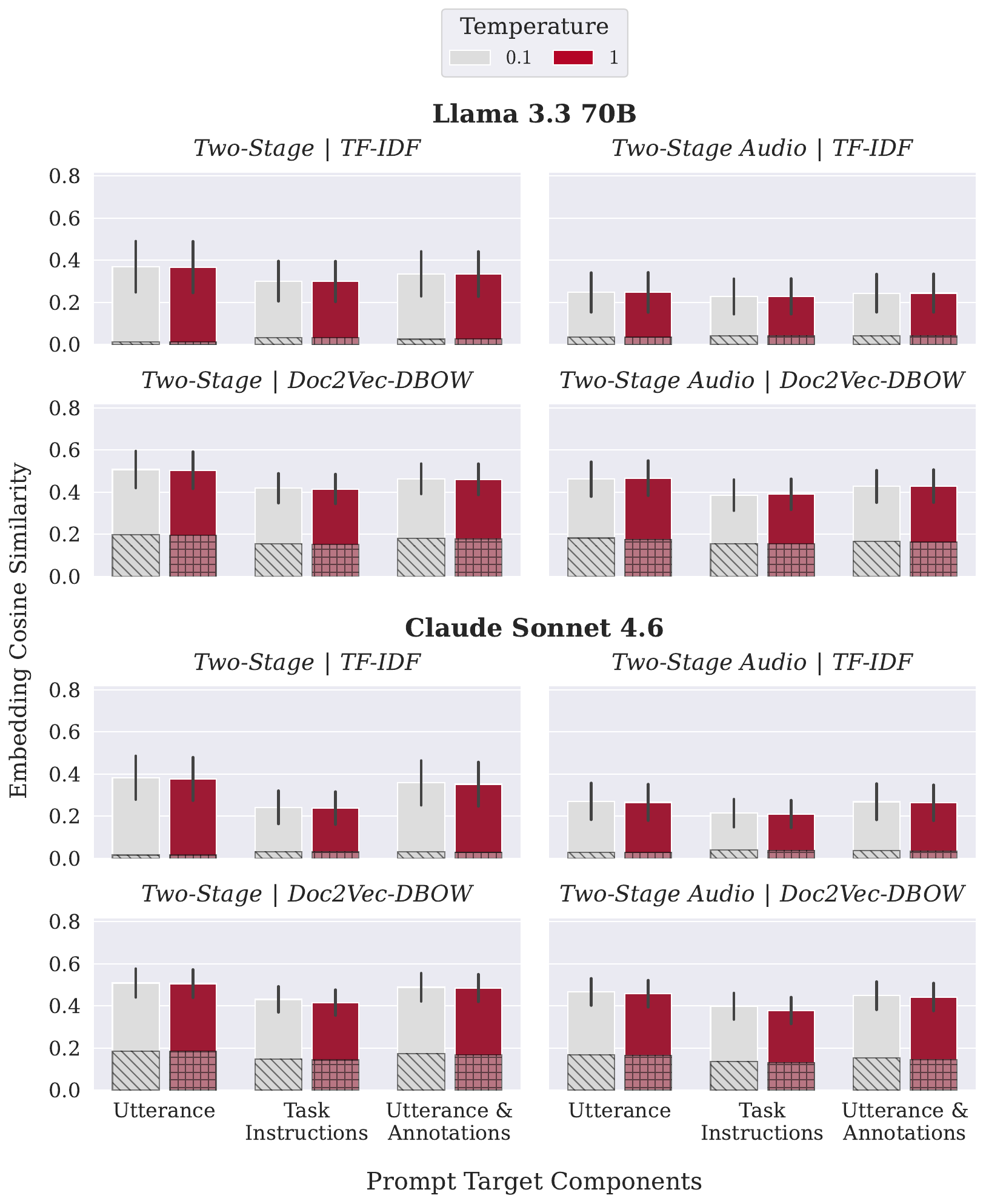}
  \caption{\textbf{Lexical and structural explanation grounding for Llama 3.3 and Claude Sonnet 4.6.} Comparison between model-generated explanations and prompt-derived target components across annotation systems via cosine similarity under TF-IDF and Doc2Vec-DBOW embeddings, with baseline comparisons depicted in the hashed regions and error bars denoting standard deviation across evaluation pairs.}
  \label{fig:extra_multi-model_explanation_quality}
\end{figure*}

The lexical and structural dimensions of explanation grounding, assessed via TF-IDF and Doc2Vec-DBOW embeddings, are presented in Figure~\ref{fig:extra_multi-model_explanation_quality}, complementing the SBERT-based semantic analysis in Section~\ref{sec:exp_results:generalizability}. Across both models, both prompt types, and both embedding methods, similarity scores to all three target components consistently exceeded baseline comparisons, indicating that explanations reflect task- and data-relevant content rather than generic financial discourse. Mirroring the temperature-stable patterns observed in the SBERT analysis, similarity remained consistent despite varying model-stochasticity conditions across all comparisons. Similarity to the utterance component also decreased under the Two-Stage Audio Prompt, as in the semantic analysis. In contrast to the semantic analysis results, similarity scores of comparisons between the explanations and both the task instructions and utterance-annotation targets decreased under the Two-Stage Audio Prompt.  

An additional notable finding (or lack thereof) concerns the presence of hallucinations in the model outputs. Neither Llama $3.3$ nor Claude Sonnet $4.6$ produced hallucination-type continuations at any system-level configuration, including at \texttt{temperature} $1.0$, the highest supported under the Azure deployments used. This stands in contrast to GPT-$4$o, which produced nine such cases at the same nominal \texttt{temperature} value, as documented in Table~\ref{tab:hallucinations}. However, as noted earlier in this appendix, this value lies at an intermediate position within GPT-$4$o's supported range, so the comparison does not reflect equivalent sampling conditions.

%%%%%%%%%%%%%%%%%%%%%%%%%%%%%%%%%%%%%%%%%%%%%%%%%%%%%%%%%%%%%%%%%%%%%%%%%%%%%%%%%%%%%%%%%%%%%%%%%%%%%%%%%%%%%%%%%%%%%%%%%%%%%%%%%%%%%%%%%%%%

\section{Utterance-Level Association}
\label{appendix:within_configuration}

This appendix provides supplementary material for the utterance-level association analyses reported in Sections~\ref{sec:exp_results:within_configuration} and \ref{sec:exp_results:generalizability}. We first describe the masking procedure and assess whether the association holds under company-level resampling and alternative similarity measures. We then test whether it persists after adjusting for utterance, explanation, and label characteristics, followed by an analysis of whether explanation consistency adds information beyond label agreement in predicting label instability for GPT-$4$o.

\subsection{Masking Procedure}
\label{appendix:within_configuration:procedure}

The placeholder token \texttt{[MASK]} replaces emotion terms, intensity terms, and numeric ratings. Emotion terms comprise the eight emotion labels, their constituent words (e.g., \textit{anger}, \textit{annoyance}), related word forms (e.g., \textit{fearful}, \textit{surprised}), and \textit{neutral}. Intensity terms comprise the intensity levels and related modifiers (e.g., \textit{present}, \textit{absent}, \textit{moderately}, \textit{strongly}). Numeric ratings from $0$ to $3$ are masked when they follow a masked term or a rating word (e.g., \textit{level}, \textit{score}). Related words that do not name an emotion or intensity, such as \textit{anticipate}, \textit{interesting}, and \textit{trusted}, are left unmasked. In total, masked tokens accounted for $8.1\%$ to $16.5\%$ of explanation tokens per annotation system.

\subsection{Sensitivity Analysis}

\begin{table*}[!t]
\caption{Kendall's $\tau_b$ between per-utterance label agreement and explanation consistency for each annotation system: masked SBERT estimates with $95\%$ confidence intervals obtained from a company-level bootstrap, and estimates computed with unmasked SBERT, TF-IDF, and Doc2Vec-DBOW explanation similarity.}
\label{tab:within_configuration_secondary}
\centering
\renewcommand{\arraystretch}{1.2}
\setlength{\tabcolsep}{4pt}
\begin{adjustbox}{max width=\textwidth}
\begin{tabular}{ccc cc ccc}
\toprule
\multicolumn{3}{c}{\textbf{Annotation System}} 
  & \multicolumn{2}{c}{\textbf{Masked SBERT}} 
  & \multicolumn{3}{c}{\textbf{Unmasked}} \\
\cmidrule(lr){1-3}\cmidrule(lr){4-5}\cmidrule(lr){6-8}
\textit{Model} & \textit{Prompt} & \texttt{temperature} 
  & \textit{Estimate} & \textit{$95\%$ CI} 
  & \textit{SBERT} & \textit{TF-IDF} & \makecell{\textit{Doc2Vec-}\\\textit{DBOW}} \\
\midrule
\multirow{10}{*}{GPT-$4$o}
  & \multirow{5}{*}{Two-Stage}                     & 0         & 0.193 & $[\phantom{-}0.170, 0.215]$ & 0.165 & 0.236 & 0.219 \\
  &                                                & $10^{-6}$ & 0.162 & $[\phantom{-}0.140, 0.186]$ & 0.133 & 0.215 & 0.207 \\
  &                                                & 0.1       & 0.123 & $[\phantom{-}0.102, 0.150]$ & 0.098 & 0.173 & 0.162 \\
  &                                                & 0.5       & 0.045 & $[\phantom{-}0.029, 0.065]$ & 0.036 & 0.088 & 0.082 \\
  &                                                & 1.0       & 0.046 & $[\phantom{-}0.027, 0.067]$ & 0.045 & 0.083 & 0.067 \\
  & \multirow{5}{*}{\shortstack{Two-Stage\\Audio}} & 0         & 0.171 & $[\phantom{-}0.149, 0.194]$ & 0.146 & 0.216 & 0.205 \\
  &                                                & $10^{-6}$ & 0.152 & $[\phantom{-}0.128, 0.175]$ & 0.125 & 0.201 & 0.192 \\
  &                                                & 0.1       & 0.127 & $[\phantom{-}0.105, 0.147]$ & 0.103 & 0.178 & 0.163 \\
  &                                                & 0.5       & 0.031 & $[\phantom{-}0.009, 0.053]$ & 0.027 & 0.084 & 0.081 \\
  &                                                & 1.0       & 0.008 & $[-0.018, 0.035]$           & 0.019 & 0.062 & 0.048 \\
\noalign{\vspace{4pt}}
\cdashline{1-8}
\noalign{\vspace{4pt}}
\multirow{4}{*}{\shortstack{Llama\\$3.3$}}
  & \multirow{2}{*}{Two-Stage}                     & 0.1       & 0.117 & $[\phantom{-}0.089, 0.146]$ & 0.119 & 0.140 & 0.169 \\
  &                                                & 1.0       & 0.100 & $[\phantom{-}0.074, 0.128]$ & 0.100 & 0.113 & 0.148 \\
  & \multirow{2}{*}{\shortstack{Two-Stage\\Audio}} & 0.1       & 0.088 & $[\phantom{-}0.062, 0.114]$ & 0.087 & 0.082 & 0.106 \\
  &                                                & 1.0       & 0.110 & $[\phantom{-}0.086, 0.137]$ & 0.104 & 0.113 & 0.140 \\
\noalign{\vspace{4pt}}
\cdashline{1-8}
\noalign{\vspace{4pt}}
\multirow{4}{*}{\shortstack{Claude\\Sonnet $4.6$}}
  & \multirow{2}{*}{Two-Stage}                     & 0.1       & 0.160 & $[\phantom{-}0.138, 0.182]$ & 0.164 & 0.206 & 0.223 \\
  &                                                & 1.0       & 0.038 & $[\phantom{-}0.018, 0.058]$ & 0.043 & 0.073 & 0.109 \\
  & \multirow{2}{*}{\shortstack{Two-Stage\\Audio}} & 0.1       & 0.139 & $[\phantom{-}0.121, 0.157]$ & 0.138 & 0.169 & 0.186 \\
  &                                                & 1.0       & 0.042 & $[\phantom{-}0.015, 0.070]$ & 0.059 & 0.069 & 0.091 \\
\bottomrule
\end{tabular}
\end{adjustbox}
\end{table*}

Table~\ref{tab:within_configuration_secondary} reports the masked SBERT estimates with confidence intervals obtained by resampling the $40$ companies in place of earnings calls, alongside estimates computed with unmasked explanation similarity. The company-level intervals excluded zero in the same annotation systems as the call-level intervals. All three unmasked measures yielded positive estimates in every annotation system, with only the unmasked SBERT interval for the GPT-$4$o Two-Stage Audio Prompt at a \texttt{temperature} of $1.0$ including zero.

Utterances whose three responses assigned identical intensities to all eight emotions comprised $69\%$ to $87\%$ of each annotation system at a \texttt{temperature} of $0.1$ or below. Within this group, the fifth percentile of masked explanation consistency ranged from $0.75$ to $0.87$, and results were nearly identical when the group was instead defined by the three responses selecting the same set of emotions.

\subsection{Covariate-Adjusted Regression}
\label{appendix:within_configuration:regression}

We fit an ordinary least squares regression of label agreement on masked explanation consistency, pooled across all $18$ configurations, with annotation system fixed effects and standard errors clustered by earnings call. The coefficient on explanation consistency was $0.0914$, with a $95\%$ confidence interval of $0.0835$ to $0.0992$, and it was $0.0906$ ($0.0827$ to $0.0985$) after adding utterance length, explanation length, position in the call, speaker role, an indicator for utterances assigned no emotion in all three responses, and the number of emotions present as covariates. Expressed in standard deviations computed within each annotation system, the adjusted coefficient corresponds to a $0.12$ standard-deviation increase in label agreement per standard-deviation increase in explanation consistency, or approximately $0.006$ in ordinal similarity.

\subsection{Label Instability Prediction}
\label{appendix:within_configuration:prediction}

\begin{table}[!t]
\caption{Prediction of label instability for GPT-$4$o over the $4{,}093$ utterances of each prompt type. The baseline model includes label agreement and the covariates, and the full model adds masked explanation consistency. Differences are the full model minus the baseline model, with $95\%$ confidence intervals obtained from a call-level bootstrap.}
\label{tab:incremental_prediction}
\centering
\renewcommand{\arraystretch}{1.2}
\setlength{\tabcolsep}{5pt}
\begin{tabular}{@{}ll cc@{}}
\toprule
\multicolumn{2}{c}{\textbf{Measure}} & \textbf{Two-Stage} & \textbf{Two-Stage Audio} \\
\midrule
\multicolumn{2}{@{}l}{\textbf{\# of Unstable Utterances}} & $1{,}897$ ($46.35\%$) & $1{,}952$ ($47.69\%$) \\
\noalign{\vspace{4pt}}
\cdashline{1-4}
\noalign{\vspace{4pt}}
\multirow{4}{*}{\textbf{AUC}}
  & Baseline Model             & $0.627$                         & $0.637$                         \\
  & Full Model                 & $0.628$                         & $0.637$                         \\
  & Difference                 & $0.0015$                        & $0.0001$                        \\
  & $95\%$ CI                  & $[-0.0006, 0.0037]$             & $[-0.0019, 0.0024]$             \\
\noalign{\vspace{4pt}}
\cdashline{1-4}
\noalign{\vspace{4pt}}
\multirow{4}{*}{\textbf{Log Loss}}
  & Baseline Model             & $0.663$                         & $0.661$                         \\
  & Full Model                 & $0.663$                         & $0.661$                         \\
  & Difference                 & $0.0000$                        & $0.0000$                        \\
  & $95\%$ CI                  & $[-0.0005, 0.0005]$             & $[-0.0007, 0.0008]$             \\
\bottomrule
\end{tabular}
\end{table}

At low temperatures, the three responses assign identical labels to most utterances, yet their explanations still vary. If this variation reflects uncertainty that label agreement does not capture, explanation consistency should help identify the utterances whose annotations change as \texttt{temperature} increases. We therefore test its contribution beyond annotation agreement in predicting label instability for GPT-$4$o. For each prompt type, we measure the instability of the annotations across temperatures rather than their incorrectness, where an utterance is considered unstable when its majority-vote annotations at \texttt{temperature} values of $0.5$ and $1.0$, obtained as described in Section~\ref{sec:exp_results:crowdsourced_quality}, differ in at least one emotion. We predict whether an utterance is unstable based on the responses generated with the same prompt type at a low \texttt{temperature} of $0.1$, using two logistic regression models. The full model builds upon the baseline model, which includes label agreement and the covariates listed in \ref{appendix:within_configuration:regression}, by adding masked explanation consistency. Both models are evaluated using five-fold cross-validation with folds grouped by earnings call, and the differences in out-of-fold area under the receiver operating characteristic curve~(AUC) and log loss are reported with $95\%$ confidence intervals obtained from $2{,}000$ bootstrap resamples of earnings calls.

As shown in Table~\ref{tab:incremental_prediction}, adding masked explanation consistency did not improve the prediction of label instability for either prompt type. The differences in AUC and log loss did not exceed $0.002$ in magnitude, and all confidence intervals included zero. Explanation consistency at a low \texttt{temperature} therefore provided no detectable information about label instability at higher temperatures beyond that of label agreement and the covariates.

\clearpage

\bibliographystyle{elsarticle-harv}
\bibliography{references}

\end{document}